\pdfoutput=1
\documentclass{article}

\usepackage[utf8]{inputenc}
\usepackage[T1]{fontenc}
\usepackage{microtype}
\usepackage{graphicx}
\graphicspath{{figs/}}
\usepackage{subcaption}
\usepackage{array}
\usepackage{booktabs}
\usepackage{placeins}
\usepackage{enumitem}
\usepackage{tikz}
\usetikzlibrary{arrows.meta,positioning,calc}
\usepackage{listings}
\usepackage{xspace}
\usepackage[hyperfootnotes=false]{hyperref}

\newcommand{\theHalgorithm}{\arabic{algorithm}}

\usepackage[preprint]{icml2027}

\usepackage{amsfonts}
\usepackage{amsmath,amssymb,mathtools}
\usepackage{nicefrac}

\newcommand{\method}{B-PAC\xspace}
\newcommand{\pkg}{\texttt{bpac}\xspace}
\newcommand{\codefootnote}{\begingroup
  \renewcommand{\thefootnote}{\fnsymbol{footnote}}\footnote[1]{Code is available at\newline\urlstyle{same}\url{https://github.com/Transfinis-Quantum-AI/bpac}.}\endgroup
}

\definecolor{bgcrimson}{HTML}{C0392B}
\definecolor{bgteal}{HTML}{148F77}
\definecolor{bgslate}{HTML}{2C3E50}
\definecolor{codegray}{HTML}{6C7A89}
\definecolor{codekw}{HTML}{1F4E79}
\definecolor{codebg}{HTML}{FAFBFC}

\newcommand{\tyes}{\textcolor{bgteal!85!black}{$\checkmark$}}
\newcommand{\tno}{\textcolor{black!45}{$\times$}}

\lstdefinestyle{icmlpy}{
  language=Python,
  basicstyle=\ttfamily\scriptsize,
  keywordstyle=\bfseries\color{codekw},
  commentstyle=\itshape\color{codegray},
  stringstyle=\color{bgteal!85!black},
  backgroundcolor=\color{codebg},
  frame=tb,
  framerule=0.45pt,
  rulecolor=\color{black!25},
  xleftmargin=4pt,
  xrightmargin=4pt,
  aboveskip=5pt,
  belowskip=5pt,
  columns=fullflexible,
  keepspaces=true,
  showstringspaces=false,
  upquote=true,
  escapeinside={(*@}{@*)}
}

\icmltitlerunning{B-PAC: Training Ten Million Logic Gates Without Real Numbers}

\begin{document}

\twocolumn[
  \icmltitle{B-PAC: Training Ten Million Logic Gates Without Real Numbers}

  \icmlsetsymbol{corresponding}{\textdagger}
  \begin{icmlauthorlist}
    \icmlauthor{Huzi Cheng}{tq,corresponding}
    \icmlauthor{Thomas Weber}{tq}
    \icmlauthor{Xiaodong Ren}{tq}
    \icmlauthor{Xiaoyu Cheng}{tq}
    \icmlauthor{Jiachen Zhao}{tq,corresponding}
  \end{icmlauthorlist}

  \icmlaffiliation{tq}{Transfinis Quantum AI}
  \icmlcorrespondingauthor{\newline\textsuperscript{\textdagger}Huzi Cheng}{hzcheng15@gmail.com}
  \icmlcorrespondingauthor{\newline\textsuperscript{\textdagger}Jiachen Zhao}{morningstarzjc@gmail.com}

  \icmlkeywords{Boolean Circuits, Logic Gate Networks, Discrete Optimization, FPGA On-Chip Learning, ICML}

  \vskip 0.3in
]

\printAffiliationsAndNotice{}

\begin{abstract}
Logic gate networks run fast at inference with multiplier-free bitwise operations, yet training them typically relies on floating-point optimization.
Continuous relaxations can require tens of gigabytes of memory at million-gate scale, whereas many existing discrete $\{0, 1\}$ methods either use a single gate primitive or have been demonstrated only on circuits with a few thousand gates.
We present \textbf{\method}\codefootnote{} (\textbf{B}oolean \textbf{P}ropagation, \textbf{A}ccumulation, and \textbf{C}onsolidation), a method that learns gate functions and wire connections directly in $\{0, 1\}$ without floating-point weights.
Each step propagates exact bit-flip effects (preserving co-flips across reconvergent paths and reducing to an $O(D)$ reverse \texttt{AND} sweep on single-wire spines), scores candidate edits in closed form from four truth-table buckets, and consolidates edits on a fixed holdout split.
Using scalar loss differences at the output, in-memory \method trains $10.24\text{M}$ deep gate slots to $58.64\%$ on CIFAR-10 in $1.9\text{ GB}$ of GPU memory (versus $59.61\%$ and $12.0\text{ GB}$ for $200$-epoch continuous relaxation), while raw-image streaming lowers peak GPU memory to $56\text{ MB}$ at $57.45\%$ accuracy.
Allocating slots to four-layer width reaches $30.80\%$ on CIFAR-100 at $10.24\text{M}$ slots (versus $30.60\%$ for relaxation) and retains $10.84\text{M}$ active LUT-2 gates after pruning in $2.1\text{ GB}$.
Replacing scalar loss differences with binary margin masks eliminates floating-point arithmetic ($54.45\%$ streaming at $10.24\text{M}$ slots), enabling a zero-DSP FPGA trainer that learns $1{,}000$-gate MNIST circuits on-chip to $92.85\%$ accuracy in $7.1\text{ s}$.
\end{abstract}

\section{Introduction}
\label{sec:intro}

\begin{figure*}[!t]
  \centering
  \includegraphics[width=\textwidth]{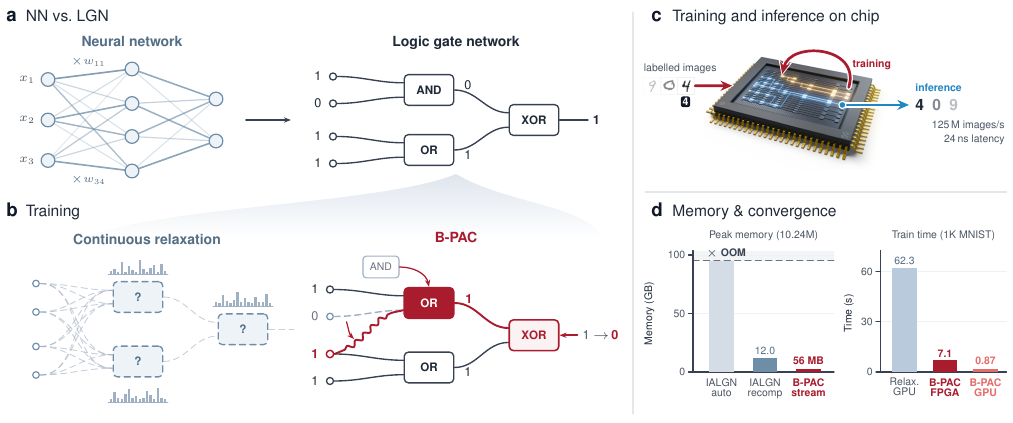}
  \caption{\textbf{Training and deploying logic gate networks.}
    \textbf{(a)} Boolean gates replace weighted sums.
    \textbf{(b)} Continuous relaxation learns distributions over gates and wires.
    \method traces sensitive paths (solid red) and edits gates or wires (wavy red).
    \textbf{(c)} On-chip training (gold) and inference (blue).
    Throughput uses preloaded MNIST images at $125\text{ MHz}$.
    \textbf{(d)} Peak GPU memory at $10.24\text{M}$ CIFAR-10 slots (Table~\ref{tab:scaling}B) and training times for $1\text{K}$-gate MNIST circuits ($49\text{K}$ images for \method, $100$ epochs for relaxation, Figure~\ref{fig:onchip}).}
  \label{fig:overview}
\end{figure*}

A Logic Gate Network (LGN) replaces floating-point multiply-accumulate operations with two-input Boolean lookup tables (LUT-2s)~\citep{petersen2022deep,petersen2024convolutional,bacellar2024dwn}.
At inference, each gate reads two binary wires and outputs one bit from a $4$-bit truth table.
A CPU or GPU can evaluate $64$ packed samples in parallel with bitwise instructions, and the same circuit maps directly to multiplier-free FPGA logic (Figure~\ref{fig:overview}a,c).
Given a fixed budget of gates and a set of labeled examples, how can we learn both the truth table of each gate and the connections between gates?

Most existing methods train LGNs through continuous relaxation (Table~\ref{tab:paradigms}).
They assign real-valued logits to the $16$ possible gate functions, optimize them with backpropagation and Adam, and discretize the circuit after training.
With fixed wiring, a gate can change its function but cannot choose which signals to combine.

Learning the wiring introduces a second set of parameters.
Dense routing~\citep{bacellar2024dwn,mommen2025method,mommen2026fully} assigns a logit to every possible upstream wire at each input pin, so storage grows quadratically with layer width.
Input-Anchored Logic Gate Networks (IALGN)~\citep{an2026depth}, CompactLogic~\citep{wang2026compactlogic}, LILogicNet~\citep{fojcik2026lilogic}, and BitLogic~\citep{buhrer2026bitlogic} restrict each gate to a fixed or resampled pool of candidates.
Even sparse routing stores logits, gradients, and Adam moments: at $10.24\text{M}$ gates ($48$ \texttt{FP32} parameters per gate in IALGN), persistent state alone takes $8.1\text{ GB}$, and batch-$100$ training peaks at $12.0\text{ GB}$ with layer-wise recomputation (fitting a $48\text{ GB}$ GPU, whereas unfused autodiff exceeds $95\text{ GB}$).

The gap between training and inference is particularly clear on an FPGA.
Existing systems typically train the network offline before circuit-specific synthesis and place-and-route~\citep{wang2019lutnet,umuroglu2020logicnets,petersen2022deep,yousefi2025mind}.
The resulting hardware evaluates the chosen gates, but learning a new circuit still requires the training system.

Training directly in $\{0,1\}$ avoids floating-point circuit weights, but the choice of primitive determines what can be learned.
Boolean backpropagation~\citep{golbert2025practical} trains $60.6$ million binary weights using a fixed composite OR-XOR neuron.
Weightless RAM networks~\citep{aleksander2009wisard,susskind2022bthowen} learn entries at fixed addresses, and Tsetlin machines~\citep{granmo2018tsetlin,prescott2023fpga} learn conjunctive clauses.
In a LUT-2 network, both the operation at each gate and the wires it reads can change.

At the gate level, the difficulty is assigning credit for a local change deep inside a circuit.
Cartesian Genetic Programming (CGP)~\citep{miller2000principles,vasicek2015cartesian,lubrano2026cgp} and simulated annealing search over discrete circuits.
Binary-weight optimizers such as Bop~\citep{helwegen2019latent} and BOLD~\citep{nguyen2024bold} target individual weights.
A change to one truth-table entry can leave the loss unchanged even when a joint edit to adjacent gates would improve it.
Reverse Derivative Ascent (F2-RDA)~\citep{wilson2021rda,wilson2022poly} propagates derivatives over $\mathbb{F}_2$.
Its linear rule can miss a flip when two paths from the same wire reconverge at a gate.

Decision tables~\citep{chatterjee2018learning} and logic-synthesis benchmarks~\citep{rai2021iwls,boroumand2021learning,cheng2024bsd} also address learning circuits from examples.
In approximate synthesis and simulation-guided resubstitution, a single propagation pass through a reference circuit can serve many local edits~\citep{mishchenko2006abc,mishchenko2007lut,possani2018unlocking,su2018batch,su2022vecbee,lee2022simulation}.
For classification, an edit can change the votes used to score other edits.
If many gates respond independently to the same errors, individually useful edits can collide.

\begin{table*}[!t]
  \caption{Learning rules and persistent state for a fixed circuit budget.
    \emph{Wires} indicates how each method selects inputs.
    \emph{Bits / Gate} includes optimizer state for continuous methods.
    \emph{10M Scale} refers to $10.24\text{M}$ allocated gates, with peak GPU memory in parentheses where available.
    \method supports all $16$ LUT-2 functions on DAGs and the $12$ that depend on the left input in deeper spine layers.
    $^\ddagger$Bits per weight, RAM entry, or literal.
    $^\star$Gate-BOLD adaptation (Table~\ref{tab:compact}).}
  \label{tab:paradigms}
  \vskip 0.06in
  \centering
  \scriptsize
  \setlength{\tabcolsep}{3.0pt}
  \renewcommand{\arraystretch}{1.15}
  \begin{tabular*}{\textwidth}{@{\extracolsep{\fill}}@{}>{\raggedright\arraybackslash}p{1.92in}llllll@{}}
    \toprule
    \textbf{Paradigm} & \textbf{16 Ops} & \textbf{Wires} & \textbf{Float-Free} & \textbf{Bits / Gate} & \textbf{10M Scale} & \textbf{On-Chip Train} \\
    \midrule
    \textbf{Cont.\ LGNs, fixed wiring} \newline DiffLogic, Gumbel-LGN, LDLGN & \tyes & \tno\ Frozen & \tno\ Float & $512\text{--}2\text{K}$ & \tyes\ ($27.7\text{ GB}$) & \tno \\
    \textbf{Cont.\ LGNs, dense routing} \newline DWN, Trainable-Conn DLGN & \tyes & \tyes\ Dense & \tno\ Float & $>100\text{K}$ & \tno\ OOM ($120\text{K}$) & \tno \\
    \textbf{Cont.\ LGNs, sparse / resampled} \newline IALGN, CompactLogic, LILogicNet, BitLogic & \tyes & \tyes\ Pool $K$ & \tno\ Float & $512\text{--}6\text{K}$ & \tyes\ ($12\text{--}95{+}\text{ GB}$) & \tno \\
    \textbf{Binary-weight neural nets} \newline Bop, BOLD & \tno\ Neuron & \tno\ Fixed & \tno\ Float / BN & $16\text{--}64^\ddagger$ & \tno\ ($16.5\%$ LUT-2$^\star$) & \tno \\
    \textbf{Weightless RAM \& automata} \newline WiSARD, BTHOWeN, Tsetlin & \tno\ RAM / AND & \tno\ Frozen & \tyes\ Int / RAM & $8\text{--}32^\ddagger$ & \tno\ Shallow & \tyes\ Clause / RAM \\
    \textbf{Constructive / Boolean-neuron} \newline Muesli, Chatterjee, Boolean BP & \tno\ Composite / freeze & \tno\ Greedy / fixed & \tno\ / \tyes\ (Bool BP) & $1\text{--}36^\ddagger$ & \tno\ ($75\%$ MNIST) & \tno \\
    \textbf{Prior $\{0,1\}$ LUT-2 learners} \newline F2-RDA, CGP, SA & \tyes & \tno\ / \tyes\ (CGP) & \tyes\ Pure $\{0,1\}$ & $4\text{--}36$ & \tno\ ($<16\text{K}$ gates) & \tno \\
    \midrule
    \textbf{\method, \texttt{float-FD}} & \textbf{\tyes} & \textbf{\tyes\ Global $K$} & \textbf{\tno\ Readout only} & \textbf{$20\text{--}36$} & \textbf{\tyes\ ($56\text{ MB}$)} & \textbf{\tno} \\
    \textbf{\method, \texttt{float-free}} & \textbf{\tyes} & \textbf{\tyes\ Global $K$} & \textbf{\tyes\ Pure int} & \textbf{$20\text{--}36$} & \textbf{\tyes\ ($56\text{ MB}$)} & \textbf{\tyes\ ($0$ DSP)} \\
    \bottomrule
  \end{tabular*}
  \vskip -0.08in
\end{table*}

Continuous relaxation uses floating-point state both to represent the circuit and to accumulate evidence for updates.
We separate the two.
In \textbf{\method} (Boolean Propagation, Accumulation, and Consolidation), the circuit consists only of wire indices and $4$-bit truth tables.
Temporary buffers hold the statistics needed to compare edits.
On a given example, any two edits that flip the same gate output have the same downstream effect.
We compute that effect once, reuse it across candidates, and update small groups of gates in sequence so that each group sees the revised votes.

We make three contributions:
\begin{enumerate}[leftmargin=1.4em,itemsep=1pt,topsep=1.5pt]
  \item \textbf{Discrete circuit learning.} We propagate exact bit-flip effects across reconvergent paths ($O(D)$ reverse \texttt{AND} sweeps on single-wire spines), score gate-and-wire edits from four truth-table buckets, and consolidate sequential stripes on a fixed holdout split.
  \item \textbf{Scaling in depth and width.} Readout-only loss differences avoid depth collapse through $150$ layers, reach $58.64\%$ on CIFAR-10 at $10.24\text{M}$ deep slots in $1.9\text{ GB}$ ($57.45\%$ in $56\text{ MB}$ streaming) and $30.80\%$ on CIFAR-100 at $D{=}4$, and retain $10.84\text{M}$ pruned LUT-2s in $2.1\text{ GB}$.
  \item \textbf{Multiplier-free on-chip training.} Binary margin masks remove all floating-point operations ($54.45\%$ streaming at $10.24\text{M}$ slots) and let a zero-DSP FPGA core train $1{,}000$-gate MNIST circuits on-chip to $92.85\%$ in $7.1\text{ s}$.
\end{enumerate}

\section{Method}
\label{sec:framework}

\begin{figure*}[!t]
  \centering
  \includegraphics[width=\textwidth]{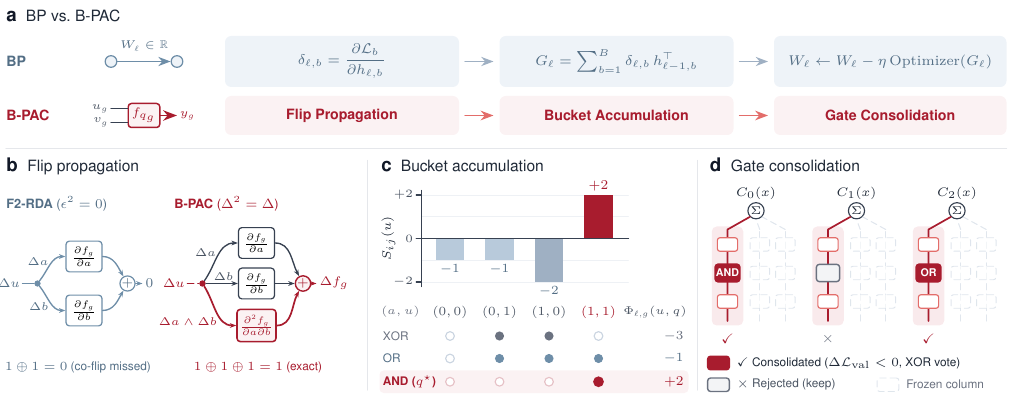}
  \caption{\textbf{One \method update.}
    \textbf{(a)} The three stages correspond to backpropagation, gradient accumulation, and parameter updates.
    \textbf{(b)} When two paths reconverge, the mixed term in Eq.~\eqref{eq:causal} recovers a flip missed by F2-RDA.
    \textbf{(c)} Filled circles select the buckets summed in Eq.~\eqref{eq:score} ($S_{\text{cur}}=0$).
    \textbf{(d)} Within a stripe (shaded), accepted edits (red) update class votes.
    Rejected edits (gray) leave the gate unchanged.}
  \label{fig:method}
\end{figure*}

Backpropagation propagates activation derivatives, accumulates weight gradients, and updates floating-point parameters.
\method performs three discrete counterparts on a Boolean circuit (Figure~\ref{fig:method}): \textbf{flip propagation} identifies which outputs depend on each gate, \textbf{bucket accumulation} scores candidate truth tables and input wires, and \textbf{gate consolidation} verifies proposed edits on held-out examples.

\subsection{Discrete Circuit Representation and Storage}
\label{sec:repr}

We encode each input as $M$ binary wires $x\in\{0,1\}^M$ using fixed threshold comparators.
Throughout training, a feed-forward circuit $\mathcal{C}$ with $G$ LUT-2 gates consists of two integer arrays,
\begin{equation}
  \label{eq:circuit}
  \begin{aligned}
    \mathcal{C} &= (\mathcal{E}, \mathcal{T}), \quad \mathcal{T} \in \{0,\dots,15\}^{G}, \\
    \mathcal{E} &\in \{0,\dots,M{+}G{-}1\}^{2G},
  \end{aligned}
\end{equation}
where $\mathcal{E}$ records the wiring and $\mathcal{T}$ records the gate functions.
Numbering gates from zero in topological order, both input indices of gate $g$ must be smaller than $M+g$.
On inputs $(a,b)$, the gate returns bit $2a+b$ of its truth table $q_g$.
Equivalently, it computes $f_{q_g}(a,b)=c_0\oplus c_1a\oplus c_2b\oplus c_3ab$ over $\mathbb{F}_2$, with coefficients determined by $q_g$.
For classification, the output wires $\mathcal{G}_c$ assigned to class $c$ contribute one vote each when active.
We predict the class with the largest count $C_c(x)=\sum_{g\in\mathcal{G}_c}y_g(x)$.

On unrestricted directed acyclic graphs (DAGs), one gate can affect every gate in a later layer.
Propagating flips from all $W$ gates of a layer over $B$ examples can therefore cost $O(W^2 B)$ per downstream layer.
An input-anchored spine~\citep{an2026depth} restricts each gate after layer $1$ to read its predecessor on the left and a primary input on the right.
A flip then follows a single path, but no gate can combine two learned features.

We group the $W$ spines into $W/B_w$ bundles of $B_w\in\{1,2,4,6\}$ parallel lanes.
Each gate keeps its own lane on the left.
Its right input can now select a primary wire or a sibling lane in the preceding layer.
This allows learned features to interact while confining the effects of an internal flip to one bundle.
The top wires either vote separately or merge into one shared root.

With $16$-bit indices, a first-layer gate occupies $16+16+4=36$ bits, one FPGA \texttt{BRAM36} word.
In deeper layers the left input is implicit.
A right index below $M$ selects a primary wire, and $M+j$ selects lane $j$ in the bundle.
These gates need only $20$ bits each, packing a $128\text{K}\times 80$ circuit into $24.66\text{ MB}$ versus $43.95\text{ MB}$ explicitly (Appendix~\ref{app:modes}).

A randomly initialized deep circuit can lose input information before any edits are made.
In the scaling experiments, we initialize the first $1\text{--}3$ layers randomly and set deeper gates to pass their left input through unchanged (\textsc{Proj\_A}, $q_g=12$, $f_{12}(a,b)=a$).
Each added layer then preserves the current function until an edit is accepted.
Layer $1$ excludes the constants $\{0,15\}$, and deeper layers exclude all four functions $\{0,5,10,15\}$ that ignore the left input.
The FPGA starts with all gates set to \textsc{Proj\_A}.

\subsection{Flip Propagation}
\label{sec:causal}

For each example, we ask whether flipping an internal wire $w\mapsto w\oplus1$ changes a downstream output.
On a tree, at most one input of each downstream gate can flip, so the linear $\mathbb{F}_2$ chain rule of F2-RDA~\citep{wilson2021rda} is exact.
When paths reconverge, both inputs can flip together.
The rule $\epsilon^2=0$ drops their interaction term (Figure~\ref{fig:method}b).

Expanding $f_g(a \oplus \Delta a, b \oplus \Delta b) \oplus f_g(a, b)$ over $\mathbb{F}_2$ with Boolean idempotence ($\Delta^2 = \Delta \in \{0, 1\}$) yields the classical Boolean difference rule~\citep{akers1959boolean,sellers1968analyzing}:
\begin{equation}
  \label{eq:causal}
  \begin{aligned}
    \Delta f_g(a, b) &= \left(\frac{\partial f_g}{\partial a} \wedge \Delta a\right) \oplus \left(\frac{\partial f_g}{\partial b} \wedge \Delta b\right) \\
    &\quad \oplus \left(\frac{\partial^2 f_g}{\partial a \partial b} \wedge \Delta a \wedge \Delta b\right),
  \end{aligned}
\end{equation}
where $\frac{\partial f_g}{\partial a} = f_g(0, b) \oplus f_g(1, b)$ and similarly for $b$.
The mixed difference $\frac{\partial^2 f_g}{\partial a \partial b} = \bigoplus_{i,j \in \{0,1\}} f_g(i, j)$ is the parity of the four truth-table entries.
Consider $f(u,u)=u\wedge u$.
The two linear terms cancel, yet flipping $u$ always flips the output.
The mixed term supplies the missing bit.

Within a bundle, a pattern $\mu$ of flips entering layer $\ell$ induces a pattern $\Delta y_\ell(\mu)$ on its outputs via Eq.~\eqref{eq:causal}.
Let $s_{\ell,b}^{(r)}(\mu)$ indicate whether this changes top output $r$ on example $b$.
At the top, $s_{D+1,b}^{(r)}(\mu)$ is bit $r$ of $\mu$.
Working backward, we compose the masks by lookup,
\[
  s_{\ell,b}^{(r)}(\mu)
  =s_{\ell+1,b}^{(r)}\bigl(\Delta y_\ell(\mu)\bigr).
\]
The zero pattern never changes an output.
Sweeping the $2^{B_w}-1$ nonzero patterns through $D$ layers costs $O((2^{B_w}-1)D)$ word operations per bundle and packed sample word (Appendix~\ref{app:causal}).
For $B_w=1$, an internal flip cannot change the primary input on the right, so $\Delta b=0$.
This gives one reverse \texttt{AND} sweep, $s_{\ell,g,b}=s_{\ell+1,g,b}\wedge\frac{\partial f_{\ell,g}}{\partial a_{\ell,g}}$.

For an edit at gate $g$ in layer $\ell$, we use the masks at $\ell+1$ to find the top-output flip pattern $\nu_{\ell,g,b}$ caused by toggling that gate.
In \texttt{float-FD} mode, a table $R_b(\nu)$ stores the loss reduction for each output flip pattern, with $R_b(0)=0$.
For cross-entropy, we scale these differences by the readout temperature $\tau$ (Appendix~\ref{app:oracle}).
If several votes flip, we compute the loss after changing them together.
The signed payoff
\[
  v_{\ell,g,b}=R_b(\nu_{\ell,g,b})(1-2y_{\ell,g,b})
\]
measures the gain from setting the gate output to one instead of zero.
The sign reverses when the current output $y_{\ell,g,b}$ is already one.
We can thus score interior gates without freezing layers~\citep{oliveira1993learning}.

\subsection{Bucket Accumulation}
\label{sec:boosting}

\begin{table*}[!t]
  \caption{MNIST accuracy and training costs at $1\text{K}$ and $8\text{K}$ gates.
    $^\star$Fixed $4 \times 250$ wiring.
    $^\dagger$Published dense-routing results~\citep{mommen2026fully} use the best test checkpoint over at least $200$ epochs.
    Our $100$-epoch runs used an RTX 5090.
    AIG counts for continuous LGNs come from $35$-epoch runs.
    $^\ddagger$Earlier \method runs cached outputs, resampled the holdout every $25$ steps, and used five bytes per gate with learned wiring.
    The $20$-epoch runs report packed $36$-bit gates.
    $^\S$Four layers of $2{,}000$ gates.
    Boolean BP~\citep{golbert2025practical} uses OR-XOR neurons.
    Bold marks the highest accuracy per budget, including published results.
    n/r denotes unreported values.}
  \label{tab:compact}
  \vskip 0.05in
  \centering
  \scriptsize
  \setlength{\tabcolsep}{4.5pt}
  \renewcommand{\arraystretch}{1.10}
  \begin{tabular*}{\textwidth}{@{\extracolsep{\fill}}@{}lrrrr@{}}
    \toprule
    \textbf{Method \& Topology} & \textbf{Persistent State} & \textbf{Active AIG} & \textbf{Train Time} & \textbf{MNIST Test ($\%$)} \\
    \midrule
    Gate-BOLD$^\star$ ($4 \times 250$, fixed-wire LUT-2 adapt.) & $0.98\text{ KB}$ & $1{,}000+$ & $14.2\text{ s}$ & $16.50$ \\
    Simulated Annealing$^\star$ ($4 \times 250$, fixed wiring) & $0.98\text{ KB}$ & $1{,}000+$ & $18.5\text{ s}$ & $26.52$ \\
    F2-RDA$^\star$ ($4 \times 250$, fixed wiring, $\epsilon^2{=}0$) & $0.98\text{ KB}$ & $1{,}180$ & $8.4\text{ s}$ & $64.30$ \\
    Boolean BP ($4$-layer OR-XOR, $60.6\text{M}$ binary weights) & $7.2\text{ MB}$ & ${\sim}15.1\text{M}$ & ${\sim}1{,}800\text{ s}$ & $75.00$ \\
    LDLGN ($1 \times 1{,}000$, fixed wiring, $35\text{ / }100\text{ ep}$) & $62.5\text{ KB}$ & $1{,}111$ & $9.6\text{ / }29.5\text{ s}$ & $75.75\text{ / }76.28$ \\ Trainable-Conn DLGN ($1 \times 1{,}000$, $100\text{ ep}$ rerun / quoted$^\dagger$) & $24.0\text{ MB}$ & $1{,}655$ & $46.3\text{ s}$ & $93.62$ ($95.6^\dagger$) \\ \textbf{\method} ($1 \times 1{,}000$, fixed wiring$^\ddagger$) & $0.98\text{ KB}$ & $489$ & $2.2\text{ s}$ & $79.48$ \\
    \textbf{\method} ($4 \times 250$, learned wiring$^\ddagger$) & $4.88\text{ KB}$ & $1{,}293$ & $5.6\text{ s}$ & $94.74$ \\
    \textbf{\method} ($1 \times 1{,}000$, learned wiring$^\ddagger$) & $4.88\text{ KB}$ & $2{,}091$ & $2.5\text{ s}$ & $95.86$ \\
    \textbf{\method} ($1 \times 1{,}000$, \texttt{float-FD}, $20$ ep) & $4.39\text{ KB}$ & n/r & $7.8\text{ s}$ & \textbf{$95.96$} \\
    \textbf{\method} ($1 \times 1{,}000$, \texttt{float-free}, $20$ ep) & $4.39\text{ KB}$ & n/r & $7.5\text{ s}$ & $94.39$ \\
    \midrule
    LDLGN ($1 \times 8{,}000$, fixed wiring) / ($4 \times 2{,}000^\S$) & $500\text{ KB}$ & $8{,}567$ & $9.3\text{ / }40.0\text{ s}$ & $89.39\text{ / }92.53^\S$ \\
    Trainable-Conn DLGN ($1 \times 8{,}000$, $35\text{ ep}$ rerun / quoted$^\dagger$) & $191.9\text{ MB}$ & $17{,}863$ & $20.8\text{ s}$ & $96.66$ (\textbf{$98.3^\dagger$}) \\
    \textbf{\method} ($4 \times 2{,}000$ spine / $1 \times 8{,}000$)$^\ddagger$ & $39.1\text{ KB}$ & $12{,}550\text{ / }16{,}719$ & $10.3\text{ / }18.9\text{ s}$ & $97.58\text{ / }97.74$ \\
    \bottomrule
  \end{tabular*}
  \vskip -0.08in
\end{table*}

We can now score a change to a gate without evaluating its downstream circuit again.
Fix the left input $a_{\ell,g,b}$ and consider one of $K$ candidate right wires $u$.
For each example $b$, a replacement truth table $q$ either preserves $y_{\ell,g,b}$ or flips it.
The four possible input pairs $(a_{\ell,g,b},u_b)$ therefore partition the batch into four buckets (Figure~\ref{fig:method}c).
We sum the signed payoffs in each bucket,
\[
  S_{ij}(u)=\sum_{b:\,(a_{\ell,g,b},u_b)=(i,j)} v_{\ell,g,b}.
\]
Let $q_{ij}=f_q(i,j)$ and $S_{\text{cur}}=\sum_b v_{\ell,g,b}\,y_{\ell,g,b}$.
Grouping the sample-wise gains by input pair gives the score
\begin{equation}
  \label{eq:score}
  \begin{aligned}
    \Phi_{\ell,g}(u, q) &= \sum_{b=1}^{B} v_{\ell,g,b}\bigl(f_q(a_{\ell,g,b}, u_b) - y_{\ell,g,b}\bigr) \\
    &= \sum_{i,j \in \{0,1\}} q_{ij}\, S_{ij}(u) - S_{\text{cur}}.
  \end{aligned}
\end{equation}
For example, AND selects $S_{11}$ alone, while XOR selects $S_{01}+S_{10}$.
All $16$ truth tables reuse the same buckets, reducing the work per table from $O(B)$ to four terms.

For each candidate wire, only $S_{11}(u)$ requires a pairwise \texttt{AND}.
We obtain $S_{10}$ and $S_{01}$ by subtracting $S_{11}$ from the left and right marginals, then recover $S_{00}$ from the total.
This reuse parallels batch error estimation in approximate logic synthesis~\citep{su2018batch,su2022vecbee}.
We discard the sums after the update.
A small penalty $\lambda\,\text{Cost}(q)$ favors simpler gates on ties, where $\text{Cost}(q)\in\{0,1,3\}$ counts AND nodes in an AND-inverter graph (AIG).

We can also edit a fan-out-free subcone jointly because only its root affects the rest of the circuit.
For a two-gate cascade, eight buckets cover the three input bits.
Such joint edits escape XOR symmetries that block single-gate steps (Appendix~\ref{app:subcone}).

\subsection{Gate Consolidation}
\label{sec:codesign}

Updating all spines against the same residual can produce duplicate gates.
We partition the width into stripes of $S=C S_c$ spines, with $S_c$ from each of the $C$ classes (Figure~\ref{fig:method}d).
We score the spines in a stripe in parallel and process successive stripes in sequence.
For a spine $g$ voting for class $c$, the leave-one-out (LOO) count is
\[
 C_c^{(-g)}(x_b)=C_c(x_b)-y_{D,g,b}.
\]
This lets us compare the old and proposed votes against the same remaining votes.
After accepting an edit, we add each vote change to its class count before scoring the next stripe.

In the scaling experiments, we split the training pool once into $80\%$ for proposals and $20\%$ for consolidation.
Each spine retains its current wire among $K\in\{16,32\}$ candidates and resamples the others at each step.
We propose the highest-scoring edit on the first split and check it on the second.
The split stays fixed, so examples used to check edits never enter the proposal pool.
Repeated checks make the holdout part of training~\citep{dwork2015reusable}, and we evaluate generalization on a separate test set.

\begin{figure*}[!t]
  \centering
  \includegraphics[width=\textwidth]{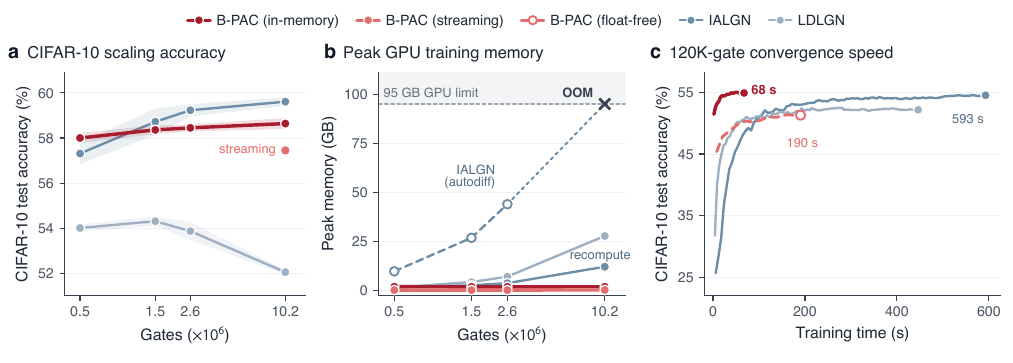}
  \caption{\textbf{CIFAR-10 scaling and training costs.}
    \textbf{(a)} Accuracy at $W{=}128\text{K}$ for coupled \method ($B_w{=}2$, $K{=}32$), streaming \method ($B_w{=}1$), and two $200$-epoch baselines~\citep{an2026depth}.
    Bands show one standard deviation ($3$ seeds for \method, $5$ for baselines).
    \textbf{(b)} Peak GPU memory for streaming probes ($B{=}128$), in-memory runs, and continuous baselines ($B{=}100$).
    The cross marks an out-of-memory failure on a $95\text{ GB}$ GPU.
    \textbf{(c)} Training time at $120\text{K}$ gates (one seed, RTX 5090).}
  \label{fig:scaling}
\end{figure*}

\textbf{Boundary finite differences (\texttt{float-FD}).}
We compute the exact change in loss at the readout for each possible pattern of output flips (Appendix~\ref{app:oracle}).
Each edit must improve both splits.
For the depth sweeps, we progressively activate layers initialized to \textsc{Proj\_A}.
To avoid replacing pass-through gates on the strength of a few examples, we use a lower confidence bound (LCB) heuristic.
On each split $\mathcal{I}$, the sample gains $g_b$ must satisfy
\[
  \sum_{b\in\mathcal{I}}g_b >
  \max\!\left(\epsilon_{\mathcal{I}},\,
  z_{\mathcal{I}}\sqrt{\sum_{b\in\mathcal{I}}g_b^2+\sigma_0^2}\right).
\]
Here $\epsilon_{\mathcal{I}}$ sets a minimum gain, $\sigma_0^2$ sets a variance floor, and $z_{\mathcal{I}}$ controls the penalty for variable gains (Table~\ref{tab:mode_plugins}).
Each edit is checked against the pre-update counts, so jointly applying accepted edits can still increase loss (Appendix~\ref{app:loso}).

\textbf{Integer updates (\texttt{float-free}).}
To eliminate floating-point arithmetic from gate updates, we replace scalar loss differences with binary margin masks.
Let $r_b$ be the highest-scoring rival to the true class $y_b$, breaking ties cyclically (Appendix~\ref{app:hardware}).
We use the integer hinge loss
\begin{equation}
  \label{eq:hinge}
  \mathcal{L}_{\text{hinge}}(x_b,y_b)=\max(0,\,m-C_{y_b}(x_b)+C_{r_b}(x_b)).
\end{equation}
If $C_{y_b}(x_b)-C_{r_b}(x_b)<m$, the positive mask $M_+$ rewards votes for $y_b$ and the negative mask $M_-$ penalizes votes for $r_b$.
Both masks are zero for all other classes and for examples that satisfy the margin.
We mask out insensitive wires and swap signs when the downstream path inverts a flip.
For packed inputs $A$ and $U$, the resulting bucket is
\[
\begin{aligned}
 S_{11}(u)={}&\operatorname{Popcount}(A\wedge U\wedge M_+)\\
              &-\operatorname{Popcount}(A\wedge U\wedge M_-).
\end{aligned}
\]
We use these counts to rank candidates, then check the exact hinge loss in Eq.~\eqref{eq:hinge} for each edit and for the stripe as a whole.
Loss must decrease on the proposal split and cannot increase on the holdout (Algorithm~\ref{alg:bpac}).

\section{Experiments}
\label{sec:experiments}

We test circuits of $384$ to $14.34\text{M}$ gates on synthetic DAGs, binary addition, and image classification.
Following unstructured LGN benchmarks~\citep{petersen2022deep,mommen2026fully,an2026depth}, image runs use flat inputs without data augmentation or convolutions to compare discrete updates with continuous relaxations on identical topologies.
Thermometer encoding yields $192$ bits per $8\times8$ digit and $46{,}080$ per CIFAR image, while MNIST uses one threshold per pixel on compact circuits and three in Table~\ref{tab:scaling}A.
Multi-scale runs hold out $5{,}000$ training images for checkpoint selection and fix an $80\%/20\%$ proposal/consolidation split.

\subsection{Compact-Budget Baselines}
\label{sec:compact}

\begin{table*}[!t]
  \caption{Multi-scale accuracy, active AIG counts, and training costs (\method: $20\%$ holdout, $3$ seeds, RTX 4090; LDLGN/IALGN~\citep{an2026depth}: $5$ seeds, $200$ ep).
    \textbf{A}: in-memory \texttt{float-FD} \method ($K{=}32$) across depth and $D{=}4$ width ($^\star$AIG for $B_w{=}1$).
    \textbf{B}: $10.24\text{M}$ ($128\text{K}{\times}80$) and $D{=}4$ wide modes (IALGN memory: RTX PRO 6000, $B{=}100$).}
  \label{tab:scaling}
  \vskip 0.03in
  \centering
  \scriptsize
  \setlength{\tabcolsep}{0.8pt}
  \renewcommand{\arraystretch}{1.00}
  \begin{tabular*}{\textwidth}{@{\extracolsep{\fill}}@{}lccccc@{}}
    \toprule
    \textbf{A. Multi-Scale Suite: Depth $D$ (Slots)} & \textbf{LDLGN} & \textbf{IALGN ($k_x{=}32$)} & \textbf{\method ($B_w{=}1$)} & \textbf{\method ($B_w{=}2$)} & \textbf{AIG ($B_w{=}2$)} \\
    \midrule
    MNIST, $W = 8{,}000$: $D = 6$ ($48\text{K}$) / $D = 100$ ($800\text{K}$) & $97.54$ / $94.31$ & \textbf{$98.22$} / \textbf{$98.33$} & $96.49$ / $96.49$ & $97.98 \pm 0.17$ / $98.00 \pm 0.06$ & $55.9\text{K}$ / $68.9\text{K}$ \\
    CIFAR-10, $W = 12{,}000$: $D = 4$ ($48\text{K}$) & $50.22 \pm 0.18$ & $53.59 \pm 0.04$ & $54.35 \pm 0.06$ & \textbf{$54.44 \pm 0.15$} & $70.7\text{K}$ \\
    CIFAR-10, $W = 12{,}000$: $D = 10$ ($120\text{K}$) & $50.87 \pm 0.36$ & $54.25 \pm 0.06$ & $54.65 \pm 0.28$ & \textbf{$54.69 \pm 0.13$} & $93.6\text{K}$ \\
    CIFAR-10, $W = 12{,}000$: $D = 50$ ($600\text{K}$) / $100$ ($1.20\text{M}$) & $45.40$ / $38.85$ & \textbf{$56.12$} / \textbf{$56.41$} & $54.79$ / $55.02$ & $54.80 \pm 0.10$ / $54.79 \pm 0.22$ & $103.6\text{K}$ / $107.6\text{K}$ \\
    CIFAR-10, $W = 12{,}000$: $D = 150$ ($1.80\text{M}$) & $22.72 \pm 1.31$ & \textbf{$56.50 \pm 0.11$} & $55.14 \pm 0.46$ & $54.67 \pm 0.10$ & $109.2\text{K}$ \\
    CIFAR-10, $W = 128{,}000$: $D = 4$ ($512\text{K}$) & $54.01 \pm 0.15$ & $57.31 \pm 0.47$ & \textbf{$58.04 \pm 0.14$} & $58.00 \pm 0.23$ & $794.0\text{K}$ \\
    CIFAR-10, $W = 128{,}000$: $D = 12$ ($1.54\text{M}$) / $20$ ($2.56\text{M}$) & $54.31$ / $53.87$ & \textbf{$58.72$} / \textbf{$59.23$} & $58.41$ / $58.38$ & $58.36 \pm 0.19$ / $58.45 \pm 0.16$ & $949.7\text{K}$ / $989.7\text{K}$ \\
    CIFAR-10, $W = 128{,}000$: $D = 80$ ($10.24\text{M}$) & $52.05 \pm 0.11$ & \textbf{$59.61 \pm 0.19$} & $58.42 \pm 0.09$ & $58.64 \pm 0.24$ & $1.04\text{M}$ \\
    CIFAR-100, $W = 128{,}000$: $D = 4$ ($512\text{K}$) / $80$ ($10.24\text{M}$) & $26.43$ / $25.16$ & \textbf{$28.84$} / \textbf{$30.60$} & $28.12$ / $27.96$ & $28.24 \pm 0.10$ / $28.30 \pm 0.13$ & $671.9\text{K}$ / $732.4\text{K}$ \\
    CIFAR-100, $D = 4$: $2.56\text{M}$ ($10.24\text{M}$) / $3.58\text{M}$ ($14.34\text{M}$) & n/r & n/r & \textbf{$30.80$} / \textbf{$30.65$} & n/r & $12.9\text{M}$ / $17.8\text{M}^\star$ \\
    \midrule
    \textbf{B. $10\text{M}{+}$ CIFAR-10 Modes ($128\text{K}{\times}80$ unless noted)} & \textbf{0-Float} & \textbf{Test Acc.\ ($\%$)} & \textbf{Active LUT-2 / AIG} & \textbf{Wall Time (s)} & \textbf{Alloc / Res (MB)} \\
    \midrule
    IALGN ($k_x{=}32, 200\text{ ep}$, custom recompute) & No & \textbf{$59.61 \pm 0.19$} & $10.24\text{M}$ (unpruned) & n/r & $12{,}328$ / $13{,}944$ \\
    \method in-mem, coupled ($B_w{=}2, K{=}32$, stage LCB) & No & $58.64 \pm 0.24$ & $497\text{K}$ / $1.04\text{M}$ & $1{,}647 \pm 25$ & $1{,}869.3$ / n/r \\
    \method in-mem, spine ($B_w{=}1, K{=}32$, stage LCB) & No & $58.42 \pm 0.09$ & $500\text{K}$ / $1.04\text{M}$ & $937 \pm 15$ & $1{,}809.9$ / n/r \\
    \method in-mem, wide ($2.56\text{M}{\times}4, B_w{=}1, K{=}32$) & No & $58.25 \pm 0.18$ & $7.70\text{M}$ / $15.78\text{M}$ & $1{,}312 \pm 8$ & $1{,}746.7$ / $1{,}926$ \\
    \method in-mem, wide ($3.58\text{M}{\times}4, B_w{=}1, K{=}32$) & No & $58.21 \pm 0.09$ & \textbf{$10.84\text{M}$ / $22.27\text{M}$} & $1{,}792 \pm 12$ & $2{,}128.5$ / $2{,}394$ \\
    \method in-mem, \texttt{float-FD} ($B_w{=}1, K{=}16, 12\text{ ep}$) & No & $57.99 \pm 0.10$ & $578\text{K}$ / $1.05\text{M}$ & $205.1 \pm 2.6$ & $1{,}399.8$ / $1{,}590$ \\
    \method raw stream, \texttt{float-FD} ($B_w{=}1, K{=}16, 12\text{ ep}$) & No & $57.45 \pm 0.07$ & $557\text{K}$ / $982\text{K}$ & $2{,}724 \pm 117$ & \textbf{$55.96$ / $72$} \\
    \method in-mem, \texttt{float-free} ($B_w{=}1, K{=}16, 12\text{ ep}$) & \textbf{Yes} & $54.66 \pm 0.30$ & $190\text{K}$ / $284\text{K}$ & \textbf{$146.8 \pm 0.3$} & $1{,}161.4$ / $1{,}280$ \\
    \method raw stream, \texttt{float-free} ($B_w{=}1, K{=}16, 12\text{ ep}$) & \textbf{Yes} & $54.45 \pm 0.12$ & \textbf{$193\text{K}$ / $276\text{K}$} & $3{,}416 \pm 143$ & \textbf{$55.96$ / $72$} \\
    \bottomrule
  \end{tabular*}
  \vskip -0.08in
\end{table*}

In earlier MNIST runs with a resampled holdout, single-layer \method reached $79.48\%$ with fixed wiring and $95.86\%$ with learned wiring at $1\text{K}$ gates (Table~\ref{tab:compact}).
At $8\text{K}$ gates, \method reached $97.74\%$, above fixed-wiring LDLGN~\citep{ruttgers2026light} and $0.56$ points below dense routing~\citep{mommen2026fully}.
On one AMD EPYC 7Y43 core, a $4\times2{,}000$ circuit ($96.41\%$) and an FP32 MLP ($97.68\%$) took $1.98$ and $69.31\,\mu\text{s}$ per image in C99 at batch $1$ ($1.31$ and $74.07\,\mu\text{s}$ prepacked at batch $64$).
On $12$-layer butterfly DAGs with fixed wiring, \method scored $95.12\%$ versus $72.46\%$ for LDLGN (Table~\ref{tab:ablations}).

\subsection{Scaling to 150 Layers and 10M+ Active Gates}
\label{sec:scaling}

\begin{figure*}[!t]
  \centering
  \includegraphics[width=\textwidth]{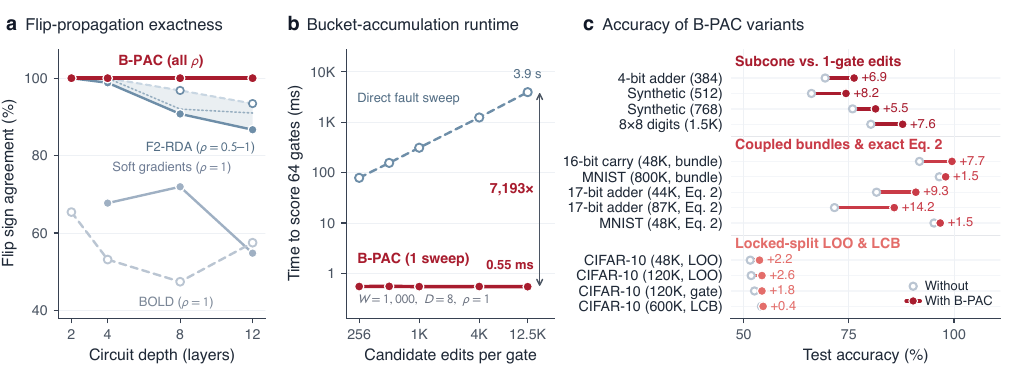}
  \caption{\textbf{Flip accuracy, scoring time, and ablations.}
    \textbf{(a)} Agreement with brute-force flips on synthetic circuits ($16$ inputs, width $32$, $3$ seeds).
    Shading spans reconvergence rates $\rho=0.5$ to $1$ for F2-RDA (dotted line, $\rho=0.75$).
    \textbf{(b)} Time to score $16$ truth tables per candidate wire for $64$ gates ($W=1{,}000$, $D=8$, $\rho=1$, RTX 4090).
    \textbf{(c)} Accuracy without (open) and with (filled) each component ($4$-bit adder on all $256$ inputs, Table~\ref{tab:ablations}).}
  \label{fig:mechanisms}
\end{figure*}

On CIFAR-10, \method exceeds the reported IALGN means at $48\text{K}$, $120\text{K}$ and $512\text{K}$ slots (Table~\ref{tab:scaling}A).
In a separate $120\text{K}$-gate run, \method completed $20$ epochs in $68\text{ s}$ and our IALGN implementation completed $100$ in $593\text{ s}$ (Figure~\ref{fig:scaling}c).
At $150$ layers ($W=12\text{K}$), \method reaches $54.67\%\text{--}55.14\%$ and fixed-wiring LDLGN falls to $22.72\%$.
At $W=128\text{K}$, coupled bundles reach $58.64\%$ at $80$ layers, $0.97$ percentage points below IALGN (Figure~\ref{fig:scaling}a).
On $100$-layer MNIST, coupling raises accuracy by $1.51$ points to $98.00\%$, within $0.33$ points of IALGN.

At $10.24\text{M}$ slots on CIFAR-100, \method averages $28.30\%$ with $80$ layers of width $128\text{K}$ ($B_w=2$), whereas four layers of width $2.56\text{M}$ average $30.80\%$, surpassing the $30.60\%$ reported for $80$-layer IALGN at the same gate budget~\citep{an2026depth}.
On CIFAR-10, pruning leaves $497\text{K}$ active LUT-2 gates in the $80$-layer bundles (where growing spines on demand reaches $58.28\%$ versus $57.86\%$ for preallocation at a matched candidate budget, Table~\ref{tab:grow_on_demand}) compared with $7.70\text{M}$ active LUT-2 gates in the four-layer circuit.
With $14.34\text{M}$ four-layer slots, \method retains $10.84\text{M}$ active LUT-2s ($22.27\text{M}$ AIGs) in $2.1\text{ GB}$ of GPU memory (Table~\ref{tab:width_10m_active}).

At $10.24\text{M}$ slots, our IALGN memory probe required $12.0\text{ GB}$ with recomputation and ran out of memory on a $95\text{ GB}$ GPU without it.
For \method, we compared in-memory and raw-image streaming runs at $B_w=1$, $K=16$ and $12$ epochs (Table~\ref{tab:scaling}B).
Streaming reduced peak allocation from $1{,}400$ to $56\text{ MB}$ in \texttt{float-FD} mode at a cost of $0.54$ accuracy points.
It took $13.3\times$ as long in this mode and $23.3\times$ as long with integer updates.

\subsection{Mechanistic Analysis and Ablations}
\label{sec:ablations}

\begin{figure*}[!t]
  \centering
  \includegraphics[width=\textwidth]{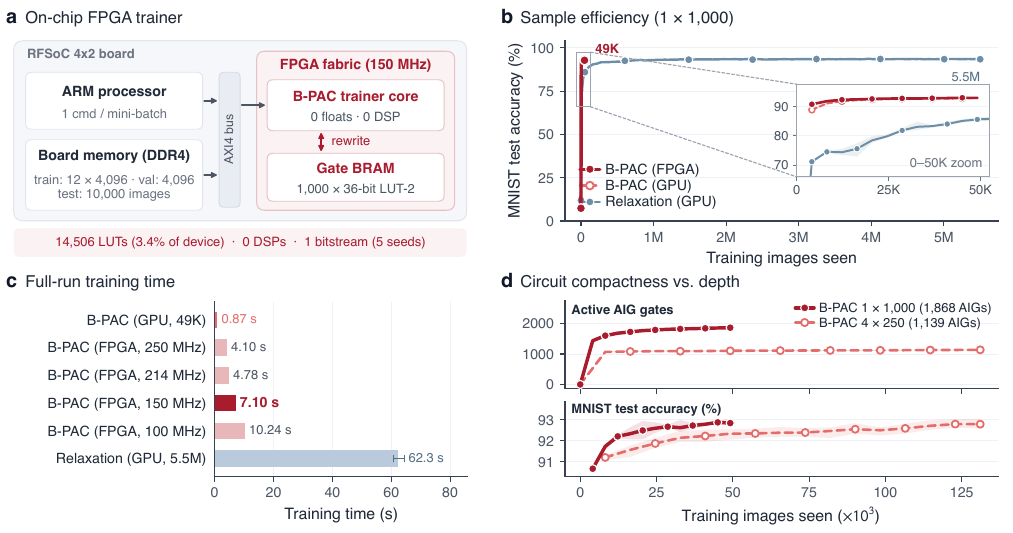}
  \caption{\textbf{On-chip MNIST training on an RFSoC 4x2.}
    \textbf{(a)} The $150\text{ MHz}$ core updates gate words without DSPs.
    \textbf{(b)} Accuracy versus images seen for $1{,}000$ gates (mean and range over five seeds for \method and three for GPU relaxation).
    \textbf{(c)} Training times at $150\text{ MHz}$ (dark) and other clock rates (light, one seed) versus GPU runs.
    \textbf{(d)} Active AIGs and accuracy for one and four layers (five seeds).}
  \label{fig:onchip}
\end{figure*}

Exact propagation agreed with brute force on the sign of every loss change tested in Figure~\ref{fig:mechanisms}a.
At depth $12$ and $\rho=1$, F2-RDA agreed on $86.7\%$.
Reusing one propagation sweep per gate reduced the time to score $12{,}544$ edits for each of $64$ gates from $3.9\text{ s}$ to $0.55\text{ ms}$ (Figure~\ref{fig:mechanisms}b).
Computing the masks by direct fault simulation took nearly the same time as Eq.~\eqref{eq:causal} when both methods reused each mask (Table~\ref{tab:fault_sim}).

The benefit of exact propagation depends on the wiring.
When deeper gates can read primary inputs ($\Delta b=0$), co-flips occur on fewer than $0.2\%$ of active evaluations, and Eq.~\eqref{eq:causal} improves $16$-bit addition over F2-RDA by $0.37$ and $0.75$ points per bit at depths $8$ and $16$.
When each layer reads only the preceding layer ($B_w \in \{4, 6\}$), co-flips occur on $16\%\text{--}51\%$ of evaluations and alter $52\%\text{--}85\%$ of consolidated edits, raising per-bit addition accuracy by $9.34$ and $14.21$ points ($14.9\%$ versus $2.5\%$ exact $17$-bit words at depth $16$) and improving layered MNIST by $0.33\text{--}1.47$ points (Table~\ref{tab:reconv_nonskip_adder17}).
Coupling lanes also compresses compositional circuits: on $24$-layer $16$-bit carry-out, four-lane bundles reach $99.51\%$ with $8{,}624$ AIGs versus $91.78\%$ and $20{,}612$ for spines (Table~\ref{tab:compositional_carry}).

The largest drop on CIFAR-10 came from updating all spines in parallel.
At $120\text{K}$ gates, accuracy fell from $54.35\%$ with sequential stripes to $23.39\%$ with a single full-width update (Table~\ref{tab:controlled_ablation}).
Removing LOO scoring or the consolidation check reduced accuracy by $2.56$ or $1.77$ points, respectively (Figure~\ref{fig:mechanisms}c).
On the $600\text{K}$ and $2.56\text{M}$ circuits, LCB reduced active AIG counts by $37.9\%$ and $42.3\%$, with accuracy changes of $+0.40$ and $-0.14$ points (Table~\ref{tab:ablations}).

\subsection{On-Chip Training on a Multiplier-Free FPGA}
\label{sec:silicon}

We train MNIST circuits directly on an RFSoC 4x2 FPGA with one reusable bitstream per topology (Figure~\ref{fig:onchip}).
Both $1 \times 1{,}000$ and $4 \times 250$ cores run at $150\text{ MHz}$ using zero DSPs, zero floating-point units, $3.4\%\text{--}4.2\%$ of CLB LUTs, $23.3\%$ / $11.5\%$ of \texttt{RAMB36}, and $35.0\%$ / $50.0\%$ of \texttt{UltraRAM}, with the ARM host issuing one \texttt{AXI4-Lite} command per mini-batch.
Starting from pass-through gates, the FPGA tests edits on each batch and $4{,}096$ holdout images, writing accepted gate words to on-chip memory.

Across five seeds, the single-layer circuit reached $92.85\pm0.15\%$ accuracy after $49{,}152$ images in $7.10\text{ s}$, and the four-layer circuit reached $92.80\pm0.20\%$ in $8.60\text{ s}$ with $39\%$ fewer AIGs.
Dynamic power on the $0.85\text{ V}$ core rail rose by $229\text{--}285\text{ mW}$ ($1.63$ and $2.45\text{ J}$) within $5.12\text{--}5.14\text{ W}$ board power ($36.4$ and $44.3\text{ J}$), and RTL simulation matched every final gate word across all ten runs (Appendix~\ref{app:hardware}).

\section{Discussion}
\label{sec:discussion}

Continuous relaxations use real-valued parameters to represent a circuit and accumulate update evidence.
Separating $20\text{--}36$-bit $\{0, 1\}$ gate state from transient four-bucket statistics explains our three regimes: mask reuse runs million-gate GPU search in $1.4\text{--}2.1\text{ GB}$, raw streaming cuts peak memory to $56\text{ MB}$ at $13\text{--}23\times$ runtime, and binary margin masks map training onto zero-DSP FPGA logic.

Preallocated layers give \method more edit sites without depth collapse because unused \textsc{Proj\_A} gates prune away.
Whether the circuit grows deep depends on the task: on flat images without convolutions, raising depth from $4$ to $80$ at $128\text{K}$ moved mean depth only from $3.06$ to $3.90$ LUT-2 stages (Table~\ref{tab:depth_dag}), whereas $24$-layer $16$-bit carry-out bundles averaged $6.94$ and reached $18$ (Table~\ref{tab:compositional_carry}).
Shifting $10.24\text{M}$ slots to four-layer width added class votes, scoring $30.80\%$ on CIFAR-100 and $58.25\%$ on CIFAR-10 (Table~\ref{tab:scaling}), though coupling and schedules differed.

Several boundaries remain: propagation restricted us to $64\text{K}$ general-DAG gates and $B_w \le 6$ bundles, consolidation needs held-out labels, integer updates cost $3.0\text{--}3.3$ CIFAR-10 points at $10.24\text{M}$ slots versus \texttt{float-FD}, and \texttt{UltraRAM} bounds standalone FPGAs near $10^3\text{--}10^4$ gates (Table~\ref{tab:fpga_postroute}).
Even within these bounds, large Boolean circuits can learn both gates and wiring directly in $\{0, 1\}$, from $10\text{M}$-gate GPU search to multiplier-free on-chip training.

\clearpage

\section*{AI Use Statement}

Large language model assistants were used for literature cross-checking, manuscript editing, and plotting-script assistance under direct author supervision.
All algorithms, mathematical derivations, hardware RTL designs, experimental measurements, and claims were verified by the authors, who take full responsibility for the contents of this paper.

\section*{Impact Statement}

This paper presents work whose goal is to advance the field of Machine Learning.
\method reduces training memory by learning gate truth tables and wiring without floating-point latent weights.
Its integer variant enables multiplier-free training on reconfigurable hardware.
There are many potential societal consequences of our work, none of which we feel must be specifically highlighted here.

\newpage
\appendix
\onecolumn
\counterwithin{table}{section}
\counterwithin{figure}{section}
\counterwithin{equation}{section}
\counterwithin{algorithm}{section}
\renewcommand{\theHalgorithm}{\thesection.\arabic{algorithm}}

\section{Boolean Difference Derivation and Fault-Simulation Benchmarks}
\label{app:causal}
\label{app:fault_sim}

Substituting the $\mathbb{F}_2$ algebraic normal form $f_g(a, b) = c_0 \oplus (c_1 \wedge a) \oplus (c_2 \wedge b) \oplus (c_3 \wedge a \wedge b)$ into $f_g(a \oplus \Delta a, b \oplus \Delta b) \oplus f_g(a, b)$ under Boolean idempotence ($\Delta^2 = \Delta$ for $\Delta a, \Delta b \in \{0,1\}$) gives the classical Boolean difference rule~\citep{akers1959boolean,sellers1968analyzing} in Equation~\eqref{eq:causal}, with partial Boolean differences $\frac{\partial f_g}{\partial a} = c_1 \oplus (c_3 \wedge b)$, $\frac{\partial f_g}{\partial b} = c_2 \oplus (c_3 \wedge a)$, and $\frac{\partial^2 f_g}{\partial a \partial b} = c_3$.
Under nilpotent differentiation ($\epsilon^2 = 0$), F2-RDA~\citep{wilson2021rda} omits the mixed term $c_3 \wedge \Delta a \wedge \Delta b$.
Whenever an upstream flip reaches both inputs simultaneously ($\Delta a = \Delta b = 1$), linear addition evaluates $\frac{\partial f_g}{\partial a} \oplus \frac{\partial f_g}{\partial b}$ instead of the true output flip, which cancels to zero on symmetric reconvergent motifs such as $f_g(u, u) = u \wedge u$ ($c_1 = c_2 = 0, c_3 = 1$).
On a bounded-cutwidth spine bundle of $B_w \ge 1$ parallel lanes, let $\mu \in \{1,\dots,2^{B_w}-1\}$ encode a non-zero joint flip pattern across the $B_w$ lane wires entering layer $\ell$, with bit $j$ giving $\Delta a_{\ell,j}(\mu) = (\mu \gg j) \ \& \ 1$ and cross-lane right inputs giving $\Delta b_{\ell,j}(\mu) = \mathbf{1}[v_{\ell,j} \ge M]\,\Delta a_{\ell,\,v_{\ell,j}-M}(\mu)$.
Applying Equation~\eqref{eq:causal} to each lane $j \in \{0,\dots,B_w-1\}$ yields the induced output flip pattern $\Delta y_\ell(\mu) \in \{0,\dots,2^{B_w}-1\}$ at the top of layer $\ell$, so the exact top-output flip indicator $s_{\ell,b}^{(r)}(\mu) \in \{0,1\}$ for bundle output $r$ satisfies the $O((2^{B_w}-1)D)$ reverse recursion $s_{\ell,b}^{(r)}(\mu) = s_{\ell+1,b}^{(r)}\bigl(\Delta y_\ell(\mu)\bigr)$ with $s_{\ell+1,b}^{(r)}(0) = 0$ and boundary $s_{D+1,b}^{(r)}(\mu) = (\mu \gg r) \ \& \ 1$.
For $B_w = 2$ ($3$ non-zero patterns $\mu \in \{01_2, 10_2, 11_2\}$), defining $c_{3,\text{top}}^{(r)} = s_{\ell+1}^{(r)}(01_2) \oplus s_{\ell+1}^{(r)}(10_2) \oplus s_{\ell+1}^{(r)}(11_2)$ evaluates the composition in three bitwise word operations per layer; for $B_w = 1$ ($\Delta b_{\ell,0} = 0$), the recursion collapses to a single reverse conjunction $s_{\ell,g,b} = s_{\ell+1,g,b} \wedge \frac{\partial f_{\ell,g}}{\partial a_{\ell,g}}$.

Table~\ref{tab:fault_sim} benchmarks NVRTC CUDA C++ kernels on a single RTX 4090 holding $64$-lane \texttt{uint64} flip masks and candidate sets ($16\text{ LUTs} \times K\text{ wires}$) fixed across unrestricted reconvergent DAGs ($\rho = 1.0$, $1{,}024$ to $96{,}000$ gates) and input-anchored spines ($D \in \{10, 150\}$).
All kernels produce bit-identical flip masks ($0$ bit discrepancies across $422\text{--}13{,}296$ co-flip events where $\Delta a \wedge \Delta b \neq 0$):
\begin{enumerate}[leftmargin=1.6em,itemsep=2pt,topsep=2pt]
  \item \textbf{Forward 64-lane propagation on unrestricted DAGs}: Propagating a $64$-lane flip word forward via Equation~\eqref{eq:causal} and propagating perturbed LUT-2 outputs $f_q(a \oplus \Delta a, b \oplus \Delta b) \oplus y_g$ have the same asymptotic cost ($1.00{\times}\text{--}1.04{\times}$ with active-cone skipping, and $1.14{\times}\text{--}1.18{\times}$ over dense perturbed-LUT evaluation at $B \in \{512, 1{,}024\}$).
  \item \textbf{Reverse-mode reduction when $\Delta a \wedge \Delta b = 0$}: Isolating the mixed co-flip term identifies the structural condition ($\Delta a \wedge \Delta b = 0$) under which $O(D^2)$ forward fault simulation collapses to one $O(D)$ reverse conjunction sweep.
    This reduction speeds up propagation by $1.99\times$ at $D = 10$ and $27.90\times$ at $D = 150$ ($111.04 \to 3.98\text{ ms}$).
  \item \textbf{End-to-end candidate edit scoring via mask-bucket decoupling}: Computing the $1$-bit downstream flip mask $s_{\ell,g,b}$ once per gate (via either Equation~\eqref{eq:causal} or perturbed-LUT propagation, $0.999{\times}\text{--}1.003{\times}$ runtime parity) and scoring all $16 K$ edits locally from four buckets via Equation~\eqref{eq:score} reduces downstream sweeps from $16 K$ to $1$ ($104.9{\times}\text{--}7{,}193{\times}$ speedup over per-candidate sweeps).
\end{enumerate}

\begin{table}[!ht]
  \caption{Controlled CUDA kernel comparison of Equation~\eqref{eq:causal} versus bit-parallel perturbed LUT-2 fault simulation across forward propagation, spine reverse collapse, and end-to-end candidate edit scoring ($64$ target gates $\times 16$ LUTs $\times K$ candidate wires).}
  \label{tab:fault_sim}
  \vskip 0.08in
  \centering
  \scriptsize
  \setlength{\tabcolsep}{2.2pt}
  \renewcommand{\arraystretch}{1.14}
  \begin{tabular*}{\textwidth}{@{\extracolsep{\fill}}llrrrr@{}}
    \toprule
    \textbf{Topology} & \textbf{Setting} & \textbf{Direct (ms)} & \textbf{Pert.+$S_{ij}$ (ms)} & \textbf{Eq.~\eqref{eq:causal}/+$S_{ij}$ (ms)} & \textbf{Speedup} \\
    \midrule
    \multicolumn{6}{@{}l}{\emph{A. Pure Forward 64-Lane Propagation on Unrestricted DAGs ($\rho = 1.0$, dense / cone skip)}} \\
    DAG $1\text{K}{\times}8$ ($8\text{K}, B{=}128$) & $1$ sweep ($1{,}303$ co-flips) & $0.205$ / $0.208$ & n/a & $0.201$ & $1.02{\times}$ / $1.03{\times}$ \\
    DAG $4\text{K}{\times}8$ ($32\text{K}, B{=}1{,}024$) & $1$ sweep ($13{,}296$ co-flips) & $1.007$ / $0.906$ & n/a & \textbf{$0.870$} & \textbf{$1.14{\times}$} / $1.04{\times}$ \\
    DAG $8\text{K}{\times}8$ ($64\text{K}, B{=}512$) & $1$ sweep ($7{,}466$ co-flips) & $1.045$ / $0.890$ & n/a & \textbf{$0.867$} & \textbf{$1.18{\times}$} / $1.03{\times}$ \\
    DAG $8\text{K}{\times}12$ ($96\text{K}, B{=}64$) & $1$ sweep ($1{,}306$ co-flips) & $0.247$ / $0.247$ & n/a & $0.242$ & $1.02{\times}$ / $1.02{\times}$ \\
    \midrule
    \multicolumn{6}{@{}l}{\emph{B. Reverse-Mode Collapse on Input-Anchored Spines ($\Delta a \wedge \Delta b = 0$, $4{,}096$ samples; gate-word ops)}} \\
    Spine $12\text{K}{\times}10$ ($120\text{K}$) & Fwd $O(D^2)$ vs.\ Rev $O(D)$ & $0.667$ ($42.2\text{M}$) & n/a & \textbf{$0.335$} ($14.6\text{M}$) & \textbf{$1.99{\times}$} \\
    Spine $12\text{K}{\times}150$ ($1.80\text{M}$) & Fwd $O(D^2)$ vs.\ Rev $O(D)$ & $111.04$ ($8.70\text{B}$) & n/a & \textbf{$3.980$} ($229.6\text{M}$) & \textbf{$27.90{\times}$} \\
    \midrule
    \multicolumn{6}{@{}l}{\emph{C. End-to-End Edit Scoring on Unrestricted DAGs ($\rho = 1.0$: $16 K$ sweeps vs.\ $1$ mask + $S_{00..11}$)}} \\
    DAG $256{\times}4$ ($B{=}128, K{=}16/784$) & $256/12{,}544$ edits & $66.8$/$3{,}261.0$ & $0.475$/$0.474$ & \textbf{$0.475$/$0.473$} & \textbf{$140.8{\times}$/$6{,}894{\times}$} \\
    DAG $1\text{K}{\times}8$ ($B{=}128, K{=}16$) & $256$ edits / gate & $78.604$ & $0.551$ & \textbf{$0.550$} & \textbf{$142.95{\times}$} \\
    DAG $1\text{K}{\times}8$ ($B{=}128, K{=}64$) & $1{,}024$ edits / gate & $310.668$ & $0.549$ & \textbf{$0.548$} & \textbf{$566.95{\times}$} \\
    DAG $1\text{K}{\times}8$ ($B{=}128, K{=}256$) & $4{,}096$ edits / gate & $1{,}236.755$ & $0.551$ & \textbf{$0.550$} & \textbf{$2{,}246.84{\times}$} \\
    DAG $1\text{K}{\times}8$ ($B{=}128, K{=}784$) & $12{,}544$ edits / gate & $3{,}929.709$ & $0.547$ & \textbf{$0.546$} & \textbf{$7{,}193.21{\times}$} \\
    DAG $4\text{K}{\times}4$ ($B{=}128, K{=}16/256$) & $256/4{,}096$ edits & $68.5$/$1{,}100.9$ & $0.653$/$0.658$ & \textbf{$0.652$/$0.657$} & \textbf{$104.9{\times}$/$1{,}674{\times}$} \\
    DAG $8\text{K}{\times}4$ ($B{=}64, K{=}16/64$) & $256/1{,}024$ edits & $119.3$/$476.4$ & $0.861$/$0.859$ & \textbf{$0.860$/$0.858$} & \textbf{$138.7{\times}$/$554.9{\times}$} \\
    \bottomrule
  \end{tabular*}
\end{table}

\FloatBarrier
\section{Closed-Form Subcone Scoring and 16-Operator Edit-Scoring Validation}
\label{app:subcone}
\label{app:oracle}

\textbf{Oriented toggle-loss identity and multi-gate subcone scoring.}
For any gate $(\ell, g)$ with current inputs $(a_{\ell,g,b}, u_b)$ and current output $y_{\ell,g,b} \in \{0,1\}$, the indicator of toggling the gate output under candidate truth table $q \in \{0,\dots,15\}$ satisfies $\mathbf{1}[f_q(a_{\ell,g,b}, u_b) \neq y_{\ell,g,b}] = (f_q(a_{\ell,g,b}, u_b) - y_{\ell,g,b})(1 - 2 y_{\ell,g,b})$.
Multiplying by $s_{\ell,g,b} \cdot r_{g,b}$ and summing over $b = 1,\dots,B$ gives the exact four-bucket inner product $\Phi_{\ell,g}(u, q)$ in Equation~\eqref{eq:score}.
For multi-gate edits restricted to fan-out-free subcones, internal child wires do not branch outside the subcone root, so the signed wire payoff $v_{\text{root},b} = s_{\text{root},b} \cdot r_{\text{root},b} \cdot (1 - 2 y_{\text{root},b})$ isolates the subcone without outer-circuit re-evaluations.
On a $2$-gate cascade $y = f_{\text{root}}(f_{\text{child}}(x_1, x_2), x_3)$ or a $3$-gate triangle $y = f_{\text{root}}(f_L(x_1, x_2), f_R(x_3, x_4))$, fixing the output polarity of internal wires (since negating a child truth table is equivalent to negating the corresponding input of $f_{\text{root}}$) reduces non-redundant child operators from $16$ to $8$.
Accumulating $8$ buckets over $(x_1, x_2, x_3) \in \{0,1\}^3$ (or pairing $z_L = f_L(x_1, x_2)$ against $z_R = f_R(x_3, x_4)$ via Equation~\eqref{eq:score}) scores all $16$ root truth tables in closed form.
This multi-gate score escapes single-gate XOR symmetries where every single-gate flip leaves loss unchanged or higher.

\textbf{Closed-form LOO softmax identity and exhaustive $16$-operator edit-scoring validation.}
For softmax cross-entropy $\mathcal{L}(C(x_b), t_b) = -\sum_{c=1}^{C} t_{b,c} \log p_{b,c}$ at temperature $\tau$ ($p_{b,c} = \operatorname{softmax}(C(x_b)/\tau)_c$ and target $t_{b,c}$), the exact leave-one-spine-out difference $\mathcal{L}(y_{D,g,b}{=}0) - \mathcal{L}(y_{D,g,b}{=}1)$ evaluates in $O(1)$ without re-summing the denominator across classes; scaling by $\tau > 0$ defines the unit-scale loss weight $w_{g,b} = \tau\bigl[\mathcal{L}(y_{D,g,b}{=}0) - \mathcal{L}(y_{D,g,b}{=}1)\bigr]$:
\begin{equation}
  \label{eq:loo_ce}
  p_{b,c}^{(-g)} = \begin{cases} p_{b,c}, & y_{D,g,b} = 0, \\ \dfrac{p_{b,c} e^{-1/\tau}}{1 + p_{b,c}(e^{-1/\tau} - 1)}, & y_{D,g,b} = 1, \end{cases}
  \qquad w_{g,b} = t_{b,c(g)} - \tau \log\!\Bigl(1 + p_{b,c(g)}^{(-g)}\bigl(e^{1/\tau} - 1\bigr)\Bigr),
\end{equation}
with $r_{g,b} = (1 - 2 y_{D,g,b})\, w_{g,b}$ (Table~\ref{tab:oracle} reports unscaled $w_{g,b} / \tau$ against brute-force $\mathcal{L}(0) - \mathcal{L}(1)$; positive $\tau$-scaling leaves candidate rankings and $Z$-normalized penalties invariant).
Even when invoked via \texttt{loss.backward()} on cross-entropy, label-smoothed, or $T = 1$ KL losses (Appendix~\ref{app:hardware}), \pkg recovers $t_{b,c} = p_{b,c} - \tau\, \partial \mathcal{L}_b / \partial C_c(x_b)$ from the $[B, C]$ readout gradient and evaluates Equation~\eqref{eq:loo_ce} rather than a first-order Taylor step (falling back to first-order gradients only for custom non-canonical losses; zero Section~\ref{sec:experiments} benchmarks use first-order readout gradients).
Table~\ref{tab:oracle} compares four candidate-scoring rules against brute-force full-circuit recomputation across all $16$ LUT-2 operators per gate on $6$-layer input-anchored spines and $4\text{--}6$-layer reconvergent DAGs, under squared-error and $10$-class cross-entropy losses ($G_c = |\mathcal{G}_c| \in \{1, 16, 64\}$ wires per class).
The four rules are: (i) an unoriented sum omitting $(1 - 2 y_{\ell,g,b})$, (ii) first-order boundary automatic differentiation $r_{g,b} \approx -(\partial \mathcal{L} / \partial \hat{z}_{b,c(g)}) \alpha_{c(g)} (1 - 2 y_{D,g,b})$, (iii) oriented per-wire LOO finite differences, and (iv) exact multi-wire finite differences across reconvergent output cones.
On all spine regimes, oriented per-wire finite differences match exhaustive recomputation at $100.0\%$ top-$1$ edit selection and machine-precision error ($\le 2.4 \times 10^{-16}$).
On reconvergent DAGs where one internal flip can toggle multiple output wires simultaneously, exact multi-wire finite differences retain $100.0\%$ top-$1$ accuracy while additive per-wire finite differences reach $95.0\%$ ($D = 4$) and $91.0\%$ ($D = 6$) on $10$-class cross-entropy.
The first-order boundary gradient cancels at unit-step squared error ($G_c = 1$) and converges to $90.6\%$ top-$1$ agreement ($r = 0.996$) by $G_c = 64$.

\begin{table}[!ht]
  \caption{Exhaustive $16$-operator edit-scoring comparison against brute-force circuit recomputation across squared-error (SqErr) and $10$-class cross-entropy (CE10) losses ($G_c$: output wires per class).}
  \label{tab:oracle}
  \vskip 0.08in
  \centering
  \scriptsize
  \setlength{\tabcolsep}{3pt}
  \renewcommand{\arraystretch}{1.14}
  \begin{tabular*}{\textwidth}{@{\extracolsep{\fill}}llrrrr@{}}
    \toprule
    \textbf{Topology \& Loss ($G_c$)} & \textbf{Scoring Rule} & \textbf{Loss MAE} & \textbf{Corr.\ $r$} & \textbf{Sign ($\%$)} & \textbf{Top-1 ($\%$)} \\
    \midrule
    Spine $D{=}6$, SqErr ($G_c{=}1$) & Unoriented / $1$st-order gradient & $0.027$ / $0.353$ & $-0.58$ / $-0.36$ & $39.1$ / $40.2$ & $0.0$ / $0.0$ \\
     & \textbf{Oriented Per-Wire FD (\method)} & \textbf{$0.0$} & \textbf{$1.000$} & \textbf{$100.0$} & \textbf{$100.0$} \\
    Spine $D{=}6$, SqErr ($G_c{=}64$) & $1$st-order gradient & $3.06 \times 10^{-4}$ & $0.996$ & $95.6$ & $90.6$ \\
     & \textbf{Oriented Per-Wire FD (\method)} & \textbf{$0.0$} & \textbf{$1.000$} & \textbf{$100.0$} & \textbf{$100.0$} \\
    Spine $D{=}6$, CE10 ($G_c{=}1$) & $1$st-order gradient & $1.05 \times 10^{-2}$ & $0.568$ & $63.1$ & $20.0$ \\
     & \textbf{Oriented Per-Wire FD (\method)} & \textbf{$2.32 \times 10^{-16}$} & \textbf{$1.000$} & \textbf{$100.0$} & \textbf{$100.0$} \\
    Spine $D{=}6$, CE10 ($G_c{=}16$) & $1$st-order gradient & $4.84 \times 10^{-3}$ & $0.852$ & $73.7$ & $47.5$ \\
     & \textbf{Oriented Per-Wire FD (\method)} & \textbf{$2.06 \times 10^{-16}$} & \textbf{$1.000$} & \textbf{$100.0$} & \textbf{$100.0$} \\
    Spine $D{=}6$, CE10 ($G_c{=}64$) & $1$st-order gradient & $1.45 \times 10^{-3}$ & $0.961$ & $86.0$ & $66.9$ \\
     & \textbf{Oriented Per-Wire FD (\method)} & \textbf{$2.38 \times 10^{-16}$} & \textbf{$1.000$} & \textbf{$100.0$} & \textbf{$100.0$} \\
    \midrule
    DAG $D{=}4$, CE10 ($G_c{=}16$) & $1$st-order gradient / Per-Wire FD & $9.20 \times 10^{-3}$ / $8.28 \times 10^{-4}$ & $0.817$ / $0.991$ & $78.4$ / $97.7$ & $61.3$ / $95.0$ \\
     & \textbf{Exact Multi-Wire FD (\method)} & \textbf{$1.39 \times 10^{-16}$} & \textbf{$1.000$} & \textbf{$100.0$} & \textbf{$100.0$} \\
    DAG $D{=}6$, CE10 ($G_c{=}16$) & $1$st-order gradient / Per-Wire FD & $9.77 \times 10^{-3}$ / $9.38 \times 10^{-4}$ & $0.687$ / $0.988$ & $75.7$ / $96.6$ & $61.3$ / $91.0$ \\
     & \textbf{Exact Multi-Wire FD (\method)} & \textbf{$2.27 \times 10^{-16}$} & \textbf{$1.000$} & \textbf{$100.0$} & \textbf{$100.0$} \\
    \bottomrule
  \end{tabular*}
\end{table}

\FloatBarrier
\section{Leave-One-Spine-Out Updates and Ablation Studies}
\label{app:loso}

The RTL commits one spine at a time ($S=1$), so $r_{g,b}$ gives the exact readout loss reduction.
For GPU stripes, the integer variant checks the joint hinge loss before committing edits.
None of the $4{,}320$ stripes at either $48\text{K}$ or $120\text{K}$ gates increased consolidation loss (Table~\ref{tab:controlled_ablation}).
In contrast, \texttt{float-FD} mode accepts spines in parallel against pre-stripe $w_{g,b}$ ($O((S_c/G_c)^2)$ softmax coupling) and updates $C_c(x_b) \leftarrow C_c(x_b) + y_{D,g,b}^{\text{new}} - y_{D,g,b}^{\text{old}}$ in $O(1)$ before scoring the next stripe.
At $120\text{K}$ gates ($S_c = 10, G_c = 1{,}200$), $94.33\%$ of committed \texttt{float-FD} stripes reduce joint consolidation cross-entropy, and the remaining $5.67\%$ add $5.2 \times 10^{-4}\text{ nats}$ on average ($\max 2.8 \times 10^{-3}\text{ nats}$), compared with $+4.56\text{ nats}$ per full-width commit without sequential stripes ($S_c = G_c = 1{,}200$).
At $10.24\text{M}$ gates ($S_c = 20, G_c = 12{,}800$, $S_c / G_c = 1/640$), $100\%$ ($7{,}680 / 7{,}680$ per seed) of committed \texttt{float-FD} streaming stripes are non-increasing on consolidation loss.
Table~\ref{tab:ablations} reports the numerical breakdown corresponding to Figure~\ref{fig:mechanisms}a,c and Section~\ref{sec:compact}, while Table~\ref{tab:controlled_ablation} isolates each mechanism one factor at a time under an identical $12$-epoch CIFAR-10 schedule ($K = 24$, $3$ seeds).

\begin{table}[!ht]
  \caption{Numerical breakdown of flip-sign agreement diagnostics (Figure~\ref{fig:mechanisms}a), fixed-schedule subcone and \textsc{Proj\_A} comparisons, and $3\text{--}5$-seed locked-split coupled-bundle, exact Eq.~\eqref{eq:causal}, and Studentized LCB ablations (Figure~\ref{fig:mechanisms}c).}
  \label{tab:ablations}
  \vskip 0.08in
  \centering
  \scriptsize
  \setlength{\tabcolsep}{3.5pt}
  \renewcommand{\arraystretch}{1.13}
  \begin{tabular*}{\textwidth}{@{\extracolsep{\fill}}lllr@{}}
    \toprule
    \textbf{Diagnostic / Controlled Ablation Setting} & \textbf{Baseline (Without Component)} & \textbf{With \method Component} & \textbf{Gain (pts / AIG)} \\
    \midrule
    \multicolumn{4}{@{}l}{\emph{Flip-Sign Agreement vs.\ Brute-Force Single-Entry Flips (Figure~\ref{fig:mechanisms}a)}} \\
    Reconvergent DAG ($D{=}12, \rho{=}1$) & F2-RDA ($\epsilon^2{=}0$): $86.7\%$ & \textbf{$100.0\%$} (exact $\Delta^2{=}\Delta$) & \textbf{$+13.3$} \\
    Coupled Bundle ($B_w{=}2, D{=}12$, $245.8\text{K}$ bits) & F2-RDA ($\epsilon^2{=}0$): $93.5\%$ & \textbf{$100.0\%$} (exact Eq.~\ref{eq:causal}) & \textbf{$+6.5$} \\
    Symmetric Motif ($z = u \wedge u$) & F2-RDA ($\epsilon^2{=}0$): $0.0\%$ & \textbf{$100.0\%$} (exact $\Delta^2{=}\Delta$) & \textbf{$+100.0$} \\
    \midrule
    \multicolumn{4}{@{}l}{\emph{2/3-Gate Subcone Resynthesis vs.\ Single-Gate Edits (Figure~\ref{fig:mechanisms}c, Group 1)}} \\
    $4$-bit Adder ($384$ gates) & $1$-gate edits: $69.37\%$ & \textbf{$76.25\%$} ($2/3$-gate subcones) & \textbf{$+6.88$} \\
    Synthetic DAG ($D{=}8, 512$ gates) & $1$-gate edits: $66.11\%$ & \textbf{$74.32\%$} ($2/3$-gate subcones) & \textbf{$+8.21$} \\
    Synthetic DAG ($D{=}12, 768$ gates) & $1$-gate edits: $75.88\%$ & \textbf{$81.35\%$} ($2/3$-gate subcones) & \textbf{$+5.47$} \\
    $8 \times 8$ Digits ($1.5\text{K}$ gates) & $1$-gate edits: $80.22\%$ & \textbf{$87.78\%$} ($2/3$-gate subcones) & \textbf{$+7.56$} \\
    \midrule
    \multicolumn{4}{@{}l}{\emph{Coupled Bundles ($B_w > 1$) \& Exact Eq.~\eqref{eq:causal} vs.\ $B_w{=}1$ / F2-RDA (Figure~\ref{fig:mechanisms}c, Group 2; locked $20\%$ split, $3\text{--}5$ seeds)}} \\
    $16$-bit Carry ($48\text{K}$, $D{=}24$, $3$ sd) & $B_w{=}1$: $91.78 \pm 0.39\%$ ($20.6\text{K}$ AIG) & \textbf{$99.51 \pm 0.19\%$} ($B_w{=}4$, $8.6\text{K}$ AIG) & \textbf{$+7.73$} ($-58.2\%$) \\
    $16$-bit Carry ($24\text{K}$, $D{=}12$, $3$ sd) & $B_w{=}1$: $90.31 \pm 2.17\%$ / F2-RDA: $98.76 \pm 0.57\%$ & \textbf{$99.49 \pm 0.23\%$} ($B_w{=}4$ Eq.~\ref{eq:causal}) & \textbf{$+9.18$} / \textbf{$+0.73$} \\
    MNIST ($800\text{K}$, $D{=}100, K{=}32$, $3$ sd) & $B_w{=}1$: $96.49 \pm 0.09\%$ & \textbf{$98.00 \pm 0.06\%$} ($B_w{=}2$ Eq.~\ref{eq:causal}) & \textbf{$+1.51$} \\
    $17$-bit Adder Non-Skip ($44\text{K}$, $D{=}8$, $5$ sd) & F2-RDA ($B_w{=}4$): $81.58 \pm 0.80\%$ & \textbf{$90.92 \pm 0.22\%$} ($B_w{=}4$ Eq.~\ref{eq:causal}) & \textbf{$+9.34$} \\
    $17$-bit Adder Non-Skip ($87\text{K}$, $D{=}16$, $5$ sd) & F2-RDA ($B_w{=}4$): $71.58 \pm 0.52\%$ & \textbf{$85.79 \pm 1.30\%$} ($B_w{=}4$ Eq.~\ref{eq:causal}) & \textbf{$+14.21$} \\
    MNIST Non-Skip ($48\text{K}$, $D{=}12$, $5$ sd) & F2-RDA ($B_w{=}4$): $95.24 \pm 0.22\%$ & \textbf{$96.71 \pm 0.05\%$} ($B_w{=}4$ Eq.~\ref{eq:causal}) & \textbf{$+1.47$} \\
    CIFAR-10 Root ($512\text{K}$, $D{=}4$, $3$ sd) & $B_w{=}1$: $57.33\%$ ($760\text{K}$) / F2-RDA: $57.46\%$ & \textbf{$57.50 \pm 0.18\%$} ($B_w{=}4$, $338\text{K}$ AIG) & \textbf{$+0.17$} ($-55.5\%$) \\
    \midrule
    \multicolumn{4}{@{}l}{\emph{Locked-Split LOO, Consolidation Gate \& Studentized LCB (Figure~\ref{fig:mechanisms}c, Group 3; CIFAR-10, $3$ seeds)}} \\
    CIFAR-10 ($48\text{K}$, LOO vs.\ $1$st-order) & No LOO: $51.57 \pm 0.50\%$ & \textbf{$53.77 \pm 0.55\%$} (exact LOO) & \textbf{$+2.20$} \\
    CIFAR-10 ($120\text{K}$, LOO vs.\ $1$st-order) & No LOO: $51.79 \pm 0.06\%$ & \textbf{$54.35 \pm 0.35\%$} (exact LOO) & \textbf{$+2.56$} \\
    CIFAR-10 ($120\text{K}$, Consolidation gate) & No $20\%$ gate: $52.58 \pm 0.10\%$ & \textbf{$54.35 \pm 0.35\%$} (locked $20\%$) & \textbf{$+1.77$} \\
    CIFAR-10 ($600\text{K}$, $12\text{K}\times 50, B_w{=}2$) & Unguarded $z{=}0$: $54.23\%$ ($168.8\text{K}$ AIG) & \textbf{$54.63 \pm 0.21\%$} (LCB, $104.9\text{K}$ AIG) & \textbf{$+0.40$} ($-37.9\%$) \\
    CIFAR-10 ($2.56\text{M}$, $128\text{K}\times 20, B_w{=}2$) & Unguarded $z{=}0$: $58.44\%$ ($1.72\text{M}$ AIG) & $58.30 \pm 0.25\%$ (LCB, $995.5\text{K}$ AIG) & $-0.14$ ($-42.3\%$) \\
    \midrule
    \multicolumn{4}{@{}l}{{\upshape\textsc{Proj\_A}} \emph{Identity Initialization vs.\ Random Deep Initialization (Section~\ref{sec:compact})}} \\
    Butterfly DAG ($D{=}12, 768$ gates) & Random init: $81.35\%$ ($684$ AIG) & $95.12\%$ ($78$ AIG) & $+13.77$ \\
    $8 \times 8$ Digits ($1.5\text{K}$ gates) & Random init: $87.33\%$ ($1{,}459$ AIG) & $91.78\%$ ($253$ AIG) & $+4.45$ \\
    \bottomrule
  \end{tabular*}
\end{table}

\begin{table}[!ht]
  \caption{Single-factor controlled ablation and post-stripe consolidation monotonicity on CIFAR-10 ($W = 12{,}000$, $D \in \{4, 10\}$ [$48\text{K}$ and $120\text{K}$ allocated LUT-2 gates], fixed $12$-epoch schedule, $K = 24$, $3$ seeds).
    Each row modifies one mechanism relative to full \method; \emph{Adv.\ Stripes} denotes the fraction of committed stripes with $\Delta \mathcal{L}_{\text{cons}} > 0$ (mean positive overshoot in nats in parentheses).}
  \label{tab:controlled_ablation}
  \vskip 0.08in
  \centering
  \scriptsize
  \setlength{\tabcolsep}{2.2pt}
  \renewcommand{\arraystretch}{1.13}
  \begin{tabular*}{\textwidth}{@{\extracolsep{\fill}}lrrrrrr@{}}
    \toprule
    \textbf{Single-Factor Variant ($12$ Epochs, $K = 24$)} & \textbf{$48\text{K}$ Test ($\%$)} & \textbf{$48\text{K}$ Adv.\ Stripes} & \textbf{$120\text{K}$ Test ($\%$)} & \textbf{$120\text{K}$ AIG} & \textbf{$120\text{K}$ Adv.\ Stripes} & \textbf{Time (s)} \\
    \midrule
    \textbf{Full \method (\texttt{float-FD}, locked $20\%$ split, $S_c{=}10$)} & \textbf{$53.77 \pm 0.55$} & $23.6\%$ ($5.1{\times}10^{-4}$) & \textbf{$54.35 \pm 0.35$} & $89{,}952$ & $5.7\%$ ($5.2{\times}10^{-4}$) & $12.6$ / $19.1$ \\
    $-$ Sequential stripes ($S_c = G_c = 1{,}200$, parallel commit) & $19.91 \pm 5.79$ & $52.8\%$ ($+7.88$) & $23.39 \pm 1.46$ & $44{,}438$ & $63.9\%$ ($+4.56$) & $10.8$ / $17.1$ \\
    $-$ LOO subtraction ($1$st-order full-sum score) & $51.57 \pm 0.50$ & $45.5\%$ ($1.6{\times}10^{-3}$) & $51.79 \pm 0.06$ & $71{,}769$ & $45.3\%$ ($1.6{\times}10^{-3}$) & $12.0$ / $19.1$ \\
    $-$ Consolidation gate ($100\%$ proposal, no $20\%$ check) & $52.07 \pm 0.19$ & $44.6\%$ ($1.5{\times}10^{-3}$) & $52.58 \pm 0.10$ & $100{,}767$ & $44.2\%$ ($1.3{\times}10^{-3}$) & $12.2$ / $19.0$ \\
    $\leftrightarrow$ Reshuffled $20\%$ split (redrawn every $8$ stripes) & $53.74 \pm 0.46$ & $6.1\%$ ($1.7{\times}10^{-4}$) & $53.99 \pm 1.10$ & $82{,}371$ & $2.9\%$ ($3.2{\times}10^{-4}$) & $12.1$ / $19.5$ \\
    $-$ Per-step candidate resampling (static $t{=}0$ $K{=}24$ pool) & $52.52 \pm 0.11$ & $30.4\%$ ($5.7{\times}10^{-4}$) & $53.47 \pm 0.46$ & $82{,}706$ & $11.0\%$ ($5.4{\times}10^{-4}$) & $12.8$ / $20.1$ \\
    $-$ $2$-gate spine subcones ($1$-gate LUT-2 edits only) & $53.40 \pm 0.65$ & $26.7\%$ ($5.7{\times}10^{-4}$) & $54.21 \pm 0.41$ & $89{,}576$ & $11.5\%$ ($5.2{\times}10^{-4}$) & $9.8$ / $16.9$ \\
    Strict \texttt{float-free} ($0$ float ops, joint hinge guard) & $50.57 \pm 0.47$ & \textbf{$0.0\%$ ($0 / 4{,}320$)} & $51.03 \pm 0.01$ & \textbf{$35{,}193$} & \textbf{$0.0\%$ ($0 / 4{,}320$)} & $12.8$ / $20.9$ \\
    \bottomrule
  \end{tabular*}
\end{table}

\FloatBarrier
\section{Pruned Path-Depth Distributions, Grow-on-Demand Spines, and General DAG Scaling}
\label{app:depth_dag}

Table~\ref{tab:depth_dag} reports active input-to-output path-depth distributions after stripping all zero-cost \textsc{Proj\_A} pass-through wires, constants, and dead nodes on the $3$-seed locked-split coupled spine bundles ($B_w = 2$) of Table~\ref{tab:scaling}A, alongside general reconvergent DAG scaling ($\rho = 1.0$).
In $80$-layer ($10.24\text{M}$ LUT-2 gates) and $150$-layer ($1.80\text{M}$ LUT-2 gates) CIFAR-10 circuits, $95\%\text{--}97\%$ of allocated gate slots remain zero-cost \textsc{Proj\_A} wires.
After pruning, active $B_w = 2$ bundles form $3.90\text{--}4.75$ LUT-2 stages on average on CIFAR-10 ($95$th percentile $6.3\text{--}7.7$, maximum $11\text{--}12$ LUT-2 stages and $19\text{--}20$ AIG levels, with $71.3\%\text{--}78.6\%$ of wires using at least $4$ stages) and $6.23$ mean stages ($14$ max, $92.8\%$ at $\ge 4$ stages) on $100$-layer MNIST, while preserving $428\text{--}4{,}457$ active cross-lane sibling links and $13\text{--}153$ reconvergent diamonds.
On general random reconvergent DAGs ($\rho = 1.0$), fixed-pass $60$-way \texttt{int64} bit-parallel forward propagation without \textsc{Proj\_A} initialization or cross-class LOO stripes benchmarks $O(W^2 B)$ sweep runtime up to $16\text{K}\text{--}64\text{K}$ gates ($83.78\%\text{--}86.50\%$ on MNIST, leaving ${\sim}98\%$ of random gates pruned), motivating bounded-cutwidth bundles (which reach $96.68\%\text{--}96.87\%$ on strict non-skip layered MNIST in Table~\ref{tab:reconv_nonskip_adder17}) at million-gate scale.

\begin{table}[!ht]
  \caption{Pruned active LUT-2 and AIG path-depth distributions on $3$-seed locked-split $B_w = 2$ spine bundles (matching Table~\ref{tab:scaling}A) and general reconvergent DAG ($\rho = 1.0$) scaling.}
  \label{tab:depth_dag}
  \vskip 0.08in
  \centering
  \scriptsize
  \setlength{\tabcolsep}{2.5pt}
  \renewcommand{\arraystretch}{1.14}
  \begin{tabular*}{\textwidth}{@{\extracolsep{\fill}}lrrrrrr@{}}
    \toprule
    \textbf{Topology ($W \times D$)} & \textbf{Gates} & \textbf{Active AIG} & \textbf{LUT-2 (Mean/P95/Max)} & \textbf{AIG Max} & \textbf{${\ge}4$ Stg.} & \textbf{Test Acc.\ ($\%$)} \\
    \midrule
    \multicolumn{7}{@{}l}{\emph{Pruned Deep-Bundle Path-Depth Distributions ($B_w = 2$, $K = 32$, locked $20\%$ split, $3$ seeds)}} \\
    CIFAR-10 Bundle $12\text{K} \times 4$ & $48\text{K}$ & $70{,}742$ & $3.13$ / $4.0$ / $4$ & $8$ & $65.9\%$ & $54.44 \pm 0.15$ \\
    CIFAR-10 Bundle $12\text{K} \times 150$ & $1.80\text{M}$ & $109{,}188$ & $4.75$ / $7.7$ / $12$ & $19$ & $78.6\%$ & $54.67 \pm 0.10$ \\
    CIFAR-10 Bundle $128\text{K} \times 4$ & $512\text{K}$ & $794{,}033$ & $3.06$ / $4.0$ / $4$ & $8$ & $64.5\%$ & $58.00 \pm 0.23$ \\
    CIFAR-10 Bundle $128\text{K} \times 80$ & $10.24\text{M}$ & $1{,}035{,}175$ & $3.90$ / $6.3$ / $11$ & $20$ & $71.3\%$ & $58.64 \pm 0.24$ \\
    MNIST Bundle $8\text{K} \times 6$ & $48\text{K}$ & $55{,}937$ & $5.05$ / $6.0$ / $6$ & $12$ & $89.1\%$ & $97.98 \pm 0.17$ \\
    MNIST Bundle $8\text{K} \times 100$ & $800\text{K}$ & $68{,}934$ & $6.23$ / $9.0$ / $14$ & $19$ & $92.8\%$ & $98.00 \pm 0.06$ \\
    CIFAR-100 Bundle $128\text{K} \times 80$ & $10.24\text{M}$ & $732{,}365$ & $3.04$ / $5.3$ / $15$ & $17$ & $58.3\%$ & $28.30 \pm 0.13$ \\
    \midrule
    \multicolumn{7}{@{}l}{\emph{General Reconvergent DAG ($\rho = 1.0$, $60$-way \texttt{int64} propagation + subcones + wire swapping)}} \\
    MNIST General DAG $4\text{K} \times 4$ & $16\text{K}$ & $448$ & $0.21$ / $1$ / $4$ & $4$ & $0.1\%$ & $85.74$ ($111\text{ s}$) \\
    MNIST General DAG $8\text{K} \times 4$ & $32\text{K}$ & $702$ & $0.18$ / $1$ / $4$ & $4$ & $0.1\%$ & $86.50$ ($427\text{ s}$) \\
    MNIST General DAG $8\text{K} \times 6$ & $48\text{K}$ & $709$ & $0.22$ / $1$ / $5$ & $5$ & $0.1\%$ & $86.02$ ($757\text{ s}$) \\
    MNIST General DAG $16\text{K} \times 4$ & $64\text{K}$ & $744$ & $0.11$ / $1$ / $3$ & $4$ & $0.0\%$ & $83.78$ ($822\text{ s}$) \\
    CIFAR-10 General DAG $8\text{K} \times 4$ & $32\text{K}$ & $707$ & $0.17$ / $1$ / $3$ & $4$ & $0.0\%$ & $26.54$ ($201\text{ s}$) \\
    \bottomrule
  \end{tabular*}
\end{table}

Table~\ref{tab:grow_on_demand} compares constructive grow-on-demand spines ($3$ seeds each at $W = 12\text{K}$ and $W = 128\text{K}$ on CIFAR-10) against pre-allocated deep spines and matched-AIG shallow $D = 6$ baselines under a permanently locked $20\%$ consolidation split: starting from $D_{\text{init}} = 1$, a spine appends a new top gate only when the proposed gate lowers locked consolidation loss.
Under matched candidate-evaluation budgets ($46.38\text{M}$ at $W = 12\text{K}$ and $262.16\text{M}$ at $W = 128\text{K}$), grow-on-demand matches or slightly exceeds pre-allocated $D = 150$ and $D = 80$ circuits ($54.53 \pm 0.63\%$ vs.\ $54.57 \pm 0.18\%$, and $58.28 \pm 0.02\%$ vs.\ $57.86 \pm 0.17\%$) using $12.4\%\text{--}14.1\%$ fewer active AIG gates.
Edit logs confirm that pre-allocated deep spines actively modify interior \textsc{Proj\_A} slots ($54.9\%$ and $50.1\%$ interior insertions).
Diagnostic $D = 50$ runs show why pruned depth stabilizes near $4.5\text{--}6$ stages on static unaugmented images: reshuffling the consolidation split across steps leaks its labels and grows active depth to $30.9$ mean stages ($99.45\%$ train, $46.04\%$ test), whereas locking the $20\%$ split stops active depth at $4.54\text{--}6.00$ mean stages.

\begin{table}[!ht]
  \caption{Constructive grow-on-demand spines ($D = 1 \to D_{\max}$ under a permanently locked $20\%$ consolidation split) versus pre-allocated deep spines ($D \in \{150, 80\}$) and matched-AIG shallow $D = 6$ baselines on CIFAR-10 ($3$ seeds).}
  \label{tab:grow_on_demand}
  \vskip 0.08in
  \centering
  \scriptsize
  \setlength{\tabcolsep}{2.5pt}
  \renewcommand{\arraystretch}{1.14}
  \begin{tabular*}{\textwidth}{@{\extracolsep{\fill}}lrrrrrr@{}}
    \toprule
    \textbf{Comparator ($W$ Regime)} & \textbf{Test Acc.\ ($\%$)} & \textbf{Active AIG} & \textbf{LUT-2 (Mean/P95/Max)} & \textbf{Int.\ Insert} & \textbf{Cand.\ Evals} & \textbf{Time (s)} \\
    \midrule
    \multicolumn{7}{@{}l}{\emph{$W = 12{,}000$ vs.\ $D = 150$ ($K = 24$, $3$ seeds)}} \\
    Pre-allocated $12\text{K} \times 150$ ($15$ ep) & $54.57 \pm 0.18$ & $103{,}810$ & $6.00$ / $10.0$ / $16$ & $54.9\%$ & $46.37\text{M}$ & $30.4$ \\
    Grow-on-demand ($15$ ep, matched ep) & $53.33 \pm 0.53$ & $54{,}728$ & $2.99$ / $5.3$ / $10$ & $0.0\%$ & $18.12\text{M}$ & $13.3$ \\
    \textbf{Grow-on-demand ($32$ ep, matched evals)} & \textbf{$54.53 \pm 0.63$} & \textbf{$89{,}145$} & \textbf{$4.77$ / $8.3$ / $16$} & $0.0\%$ & \textbf{$46.38\text{M}$} & $35.0$ \\
    Fixed shallow $12\text{K} \times 6$ ($15$ ep) & $53.99 \pm 0.44$ & $76{,}850$ & $4.41$ / $6.0$ / $6$ & $16.2\%$ & $30.24\text{M}$ & $15.6$ \\
    Fixed shallow $16.2\text{K} \times 6$ (matched AIG) & \textbf{$55.18 \pm 0.44$} & $111{,}761$ & $4.09$ / $6.0$ / $6$ & $23.7\%$ & $40.82\text{M}$ & $21.0$ \\
    \midrule
    \multicolumn{7}{@{}l}{\emph{$W = 128{,}000$ vs.\ $D = 80$ ($10.24\text{M}$ LUT-2 gates, $K = 16$, $3$ seeds)}} \\
    Pre-allocated $128\text{K} \times 80$ ($12$ ep) & $57.86 \pm 0.17$ & $1{,}012{,}461$ & $4.54$ / $9.0$ / $14$ & $50.1\%$ & $262.14\text{M}$ & $191.9$ \\
    Grow-on-demand ($12$ ep, matched ep) & $57.30 \pm 0.23$ & $566{,}606$ & $2.07$ / $4.0$ / $9$ & $0.0\%$ & $90.55\text{M}$ & $83.1$ \\
    \textbf{Grow-on-demand ($30$ ep, matched evals)} & \textbf{$58.28 \pm 0.02$} & \textbf{$887{,}316$} & \textbf{$3.31$ / $6.0$ / $11$} & $0.0\%$ & \textbf{$262.16\text{M}$} & $264.3$ \\
    Fixed shallow $128\text{K} \times 6$ ($12$ ep) & $57.80 \pm 0.07$ & $849{,}048$ & $3.61$ / $6.0$ / $6$ & $23.7\%$ & $172.03\text{M}$ & $106.3$ \\
    Fixed shallow $152.7\text{K} \times 6$ (matched AIG) & $57.62 \pm 0.11$ & $993{,}616$ & $3.54$ / $6.0$ / $6$ & $23.6\%$ & $205.18\text{M}$ & $126.5$ \\
    \bottomrule
  \end{tabular*}
\end{table}

Table~\ref{tab:width_10m_active} evaluates width-axis capacity scaling at fixed shallow depth $D = 4$ ($B_w = 1, K = 32, 11\text{ epochs}$, locked $20\%$ split at $t = 0$, $3$ seeds) across CIFAR-10 and CIFAR-100, scaling stripe width $S = C S_c$ proportionally with $W$ ($640\text{--}1{,}280$ steps per epoch) so temporary buffers stay within $2.2\text{ GB}$.
Unlike $80$-layer spines where ${\sim}95\%$ of slots remain zero-cost \textsc{Proj\_A} wires, $D = 4$ retains $75.6\%$ active LUT-2 slots on CIFAR-10 and $65.2\%$ on CIFAR-100.
At $10.24\text{M}$ slots on CIFAR-100, the four-layer circuit has $25{,}600$ votes per class and achieves $30.80 \pm 0.19\%$ accuracy.
The $80$-layer \method circuit has $1{,}280$ votes per class and achieves $28.30 \pm 0.13\%$ ($B_w=2$, Table~\ref{tab:scaling}A).
At the same gate budget, \citet{an2026depth} report $30.60 \pm 0.06\%$ for $80$-layer IALGN over five seeds.
At $W = 3.584\text{M}, D = 4$ ($14.34\text{M}$ slots), CIFAR-10 retains $10{,}837{,}782$ net pruned LUT-2 gates ($22{,}268{,}602$ active AIGs) within $2{,}128.5\text{ MB}$ of peak allocated GPU memory, with zero unpacked pure-integer forward mismatches across all $24$ trained circuits.

\begin{table}[!ht]
  \caption{Width-axis effective capacity scaling at fixed depth $D = 4$ ($B_w = 1, K = 32, 11\text{ epochs}$, locked $20\%$ split at $t = 0$, $3$ seeds on RTX 4090; unpacked pure-integer forward parity error $= 0$ on all $24$ models).}
  \label{tab:width_10m_active}
  \vskip 0.08in
  \centering
  \scriptsize
  \setlength{\tabcolsep}{2.0pt}
  \renewcommand{\arraystretch}{1.13}
  \begin{tabular*}{\textwidth}{@{\extracolsep{\fill}}lrrrrrrr@{}}
    \toprule
    \textbf{Dataset \& Topology ($W \times 4$)} & \textbf{Slots ($G_c$)} & \textbf{Test Acc.\ ($\%$)} & \textbf{Active LUT-2 ($\%$)} & \textbf{Active AIG} & \textbf{LUT-2 (Mean/P95/Max)} & \textbf{Alloc / Res (MB)} & \textbf{Time (s)} \\
    \midrule
    CIFAR-10, $128\text{K} \times 4$ & $512\text{K}$ ($12.8\text{K}$) & $57.52 \pm 0.39$ & $379\text{K}$ ($74.0\%$) & $766\text{K}$ & $2.96$ / $4$ / $4$ & $835.8$ / $976$ & $85.4$ \\
    CIFAR-10, $640\text{K} \times 4$ & $2.56\text{M}$ ($64\text{K}$) & $58.20 \pm 0.17$ & $1.93\text{M}$ ($75.6\%$) & $3.97\text{M}$ & $3.02$ / $4$ / $4$ & $1{,}252.8$ / $1{,}406$ & $346.3$ \\
    CIFAR-10, $2.56\text{M} \times 4$ (iso-$10.24\text{M}$) & $10.24\text{M}$ ($256\text{K}$) & \textbf{$58.25 \pm 0.18$} & $7.70\text{M}$ ($75.2\%$) & $15.78\text{M}$ & $3.01$ / $4$ / $4$ & $1{,}746.7$ / $1{,}926$ & $1311.7$ \\
    CIFAR-10, $3.584\text{M} \times 4$ (${>}10\text{M}$ active) & $14.34\text{M}$ ($358.4\text{K}$) & $58.21 \pm 0.09$ & \textbf{$10.84\text{M}$ ($75.6\%$)} & \textbf{$22.27\text{M}$} & $3.02$ / $4$ / $4$ & $2{,}128.5$ / $2{,}394$ & $1792.2$ \\
    \midrule
    CIFAR-100, $128\text{K} \times 4$ & $512\text{K}$ ($1.28\text{K}$) & $27.92 \pm 0.20$ & $330\text{K}$ ($64.4\%$) & $609\text{K}$ & $2.58$ / $4$ / $4$ & $900.9$ / $1{,}014$ & $83.9$ \\
    CIFAR-100, $640\text{K} \times 4$ & $2.56\text{M}$ ($6.4\text{K}$) & $30.33 \pm 0.16$ & $1.70\text{M}$ ($66.5\%$) & $3.26\text{M}$ & $2.66$ / $4$ / $4$ & $1{,}317.0$ / $1{,}528$ & $342.1$ \\
    CIFAR-100, $2.56\text{M} \times 4$ (iso-$10.24\text{M}$) & $10.24\text{M}$ ($25.6\text{K}$) & \textbf{$30.80 \pm 0.19$} & $6.76\text{M}$ ($66.0\%$) & $12.95\text{M}$ & $2.64$ / $4$ / $4$ & $1{,}810.9$ / $2{,}052$ & $1303.0$ \\
    CIFAR-100, $3.584\text{M} \times 4$ & $14.34\text{M}$ ($35.8\text{K}$) & $30.65 \pm 0.25$ & \textbf{$9.35\text{M}$ ($65.2\%$)} & \textbf{$17.84\text{M}$} & $2.61$ / $4$ / $4$ & $2{,}193.6$ / $2{,}510$ & $1790.0$ \\
    \bottomrule
  \end{tabular*}
\end{table}

To test whether \method learns deep reconvergent circuits when the target function requires multi-stage Boolean composition, Table~\ref{tab:compositional_carry} evaluates $16$-bit unsigned binary addition carry-out ($32$ input wires, $y = \mathbf{1}[A + B \ge 2^{16}]$) sampled uniformly over carry-propagation chain lengths $L \in \{1, \dots, 16\}$ ($24{,}000$ train / $4{,}000$ val / $8{,}000$ test, locked $20\%$ split, $25$ epochs, $3$ seeds).
At fixed width $W = 2{,}000$, independent single-wire spines ($B_w = 1$) plateau at $90.31\%\text{--}91.78\%$ even at $D = 24$ ($20{,}612$ active AIGs).
Coupling $B_w = 4$ sibling lanes into a shared bundle root with exact $15$-mask Equation~\eqref{eq:causal} propagation lifts accuracy to $99.34 \pm 0.23\%$ at $D = 6$ ($6{,}457$ active AIGs), $99.49 \pm 0.23\%$ at $D = 12$ ($7{,}590$ AIGs; $+0.73$ points and $2.5\times$ lower standard deviation than linear F2-RDA's $98.76 \pm 0.57\%$), and $99.51 \pm 0.19\%$ at $D = 24$ ($8{,}624$ AIGs, $1{,}978$ active cross-lane links, $893$ reconvergent fan-out gates, max $18$ LUT-2 / $21$ AIG depth).
Across all three depths, $B_w = 4$ with exact Equation~\eqref{eq:causal} surpasses the $4\times$-wider shallow $8\text{K} \times 6$ baseline ($99.09 \pm 0.14\%$, $49{,}151$ active AIGs) using $5.7\text{--}7.6\times$ fewer active AIG gates.

\begin{table}[!ht]
  \caption{Controlled compositional depth and exact flip-propagation benchmark on $16$-bit binary ripple-carry addition carry-out ($32$ binary wires, balanced carry-chain length $L \in \{1,\dots,16\}$, locked $20\%$ split, $25$ epochs, $3$ seeds; unpacked integer parity error $= 0$ on all runs).}
  \label{tab:compositional_carry}
  \vskip 0.08in
  \centering
  \scriptsize
  \setlength{\tabcolsep}{2.4pt}
  \renewcommand{\arraystretch}{1.14}
  \begin{tabular*}{\textwidth}{@{\extracolsep{\fill}}lrrrrrrr@{}}
    \toprule
    \textbf{Topology ($W \times D$, Bundle)} & \textbf{Gates} & \textbf{Active AIG} & \textbf{Sib.\ / Rec.} & \textbf{LUT-2 (Mean/P95/Max)} & \textbf{AIG Max} & \textbf{Time (s)} & \textbf{Test Acc.\ ($\%$)} \\
    \midrule
    $2\text{K} \times 6$, $B_w{=}1$ Spine & $12\text{K}$ & $10{,}007$ & $0$ / $0$ & $4.08$ / $6.0$ / $6$ & $11$ & $27.5$ & $91.62 \pm 0.33$ \\
    $2\text{K} \times 6$, $B_w{=}4$ F2-RDA ($\epsilon^2{=}0$) & $12\text{K}$ & $6{,}575$ & $1{,}392$ / $401$ & $4.75$ / $6.0$ / $6$ & $12$ & $33.3$ & $99.12 \pm 0.19$ \\
    \textbf{$2\text{K} \times 6$, $B_w{=}4$ Exact Eq.~\eqref{eq:causal}} & $12\text{K}$ & \textbf{$6{,}457$} & $1{,}367$ / $398$ & $4.73$ / $6.0$ / $6$ & $11$ & $38.8$ & \textbf{$99.34 \pm 0.23$} \\
    \midrule
    $2\text{K} \times 12$, $B_w{=}1$ Spine & $24\text{K}$ & $11{,}595$ & $0$ / $0$ & $4.99$ / $8.7$ / $12$ & $14$ & $45.5$ & $90.31 \pm 2.17$ \\
    $2\text{K} \times 12$, $B_w{=}4$ F2-RDA ($\epsilon^2{=}0$) & $24\text{K}$ & $6{,}730$ & $1{,}457$ / $465$ & $5.29$ / $8.7$ / $12$ & $17$ & $57.1$ & $98.76 \pm 0.57$ \\
    \textbf{$2\text{K} \times 12$, $B_w{=}4$ Exact Eq.~\eqref{eq:causal}} & $24\text{K}$ & \textbf{$7{,}590$} & $1{,}605$ / $558$ & $5.68$ / $9.3$ / $12$ & $18$ & $67.8$ & \textbf{$99.49 \pm 0.23$} \\
    \midrule
    $2\text{K} \times 24$, $B_w{=}1$ Spine & $48\text{K}$ & $20{,}612$ & $0$ / $0$ & $8.90$ / $13.7$ / $21$ & $21$ & $61.9$ & $91.78 \pm 0.39$ \\
    $2\text{K} \times 24$, $B_w{=}4$ F2-RDA ($\epsilon^2{=}0$) & $48\text{K}$ & $8{,}811$ & $1{,}987$ / $884$ & $7.24$ / $13.0$ / $20$ & $26$ & $89.4$ & $99.46 \pm 0.29$ \\
    \textbf{$2\text{K} \times 24$, $B_w{=}4$ Exact Eq.~\eqref{eq:causal}} & $48\text{K}$ & \textbf{$8{,}624$} & $1{,}978$ / $893$ & \textbf{$6.94$ / $12.3$ / $18$} & $21$ & $108.5$ & \textbf{$99.51 \pm 0.19$} \\
    \midrule
    Wide shallow $8\text{K} \times 6$, $B_w{=}1$ ($4\times$ width) & $48\text{K}$ & $49{,}151$ & $0$ / $0$ & $3.78$ / $6.0$ / $6$ & $12$ & $53.4$ & $99.09 \pm 0.14$ \\
    \bottomrule
  \end{tabular*}
\end{table}

Table~\ref{tab:reconv_nonskip_adder17} isolates exact Equation~\eqref{eq:causal} propagation ($\Delta^2 = \Delta$) against linear F2-RDA ($\epsilon^2 = 0$) across five seeds under matched initialization, candidate sampling, four-bucket scoring, and locked $20\%$ consolidation splits, switching only the reverse propagation rule.
We evaluate two regimes: (i) full $16$-bit binary addition predicting all $17$ output bits ($S_0,\dots,S_{15}, C_{16}$, $32$ input wires balanced over carry-chain lengths $L \in \{1,\dots,16\}$, $W = 5{,}440, B_w = 4, D \in \{8, 16\}$) comparing primary-input skip routing against strict non-skip layered routing (where layers $\ell \ge 2$ read only layer-$(\ell{-}1)$ bundle siblings via two-input LUT-2s); and (ii) strict non-skip layered MNIST ($784$-bit inputs) across both $15$-mask ($B_w = 4, W = 4{,}000$) and $63$-mask ($B_w = 6, W = 4{,}800$) bundles at $D \in \{6, 12\}$.
During training we log three counterfactual diagnostics without perturbing random-number streams: the active fraction of the mixed co-flip term $\frac{\partial^2 f_g}{\partial a \partial b} \wedge \Delta a \wedge \Delta b = 1$ (\emph{Mix}), the fraction of gates whose top-$1$ candidate $(u^\star, q^\star)$ changes when the mixed term is omitted (\emph{Top-1}), and the fraction of consolidated edits that differ under the locked $20\%$ split (\emph{Edit}).
When primary-input skips are permitted, deeper gates route directly to primary inputs ($\Delta b = 0$), keeping co-flip activity below $0.2\%$ and accepted-edit divergence near $4.2\%$.
Under strict non-skip layered reconvergence, co-flips fire on $16\%\text{--}51\%$ of active evaluations and alter $52\%\text{--}85\%$ of consolidated edits, lifting $17$-bit addition per-bit accuracy by $+9.34$ points at $D = 8$ ($26.7\%$ vs.\ $7.1\%$ exact $17$-bit word accuracy) and $+14.21$ points at $D = 16$ ($14.9\%$ vs.\ $2.5\%$ exact words), while improving every non-skip MNIST configuration by $+0.33\text{--}1.47$ points.

\begin{table}[!ht]
  \caption{Controlled $5$-seed isolation of exact Equation~\eqref{eq:causal} ($\Delta^2 = \Delta$) versus linear F2-RDA ($\epsilon^2 = 0$) on full $17$-output $16$-bit binary addition ($S_0\dots S_{15}, C_{16}$; reporting per-bit, upper-$5$-bit $S_{12}\dots C_{16}$, and exact $17$-bit word accuracy) and strict non-skip layered MNIST ($15$-mask $B_w = 4$ and $63$-mask $B_w = 6$), with co-flip trigger, top-$1$ proposal change, and consolidated edit change rates (unpacked integer parity error $= 0$ on all $80$ runs).}
  \label{tab:reconv_nonskip_adder17}
  \vskip 0.08in
  \centering
  \scriptsize
  \setlength{\tabcolsep}{2.0pt}
  \renewcommand{\arraystretch}{1.12}
  \begin{tabular*}{\textwidth}{@{\extracolsep{\fill}}llrrrrr@{}}
    \toprule
    \textbf{Task, Wiring \& Topology} & \textbf{Propagation} & \textbf{Per-Bit / Test ($\%$)} & \textbf{Hi-5 / Word-17 ($\%$)} & \textbf{Active AIG} & \textbf{Mix / Top-1 / Edit ($\%$)} & \textbf{Time (s)} \\
    \midrule
    \multicolumn{7}{@{}l}{\emph{A. Complete $16$-Bit Addition, All $17$ Outputs ($W = 5{,}440, B_w = 4, 18\text{ ep}, 5$ seeds)}} \\
    Allow-Skip, $D{=}8$ ($43.5\text{K}$) & F2-RDA ($\epsilon^2{=}0$) & $87.92 \pm 1.19$ & $78.4$ / $19.0 \pm 3.0$ & $8{,}357$ & $0.2$ / $7.7$ / $4.2$ & $40.8$ \\
     & \textbf{Exact Eq.~\eqref{eq:causal}} & \textbf{$88.29 \pm 1.11$} & \textbf{$78.5$ / $19.4 \pm 3.2$} & $8{,}579$ & $0.2$ / $7.8$ / $4.2$ & $44.1$ \\
    Allow-Skip, $D{=}16$ ($87.0\text{K}$) & F2-RDA ($\epsilon^2{=}0$) & $88.86 \pm 0.65$ & $78.3$ / $21.1 \pm 1.8$ & $8{,}948$ & $0.1$ / $7.3$ / $4.3$ & $69.8$ \\
     & \textbf{Exact Eq.~\eqref{eq:causal}} & \textbf{$89.61 \pm 0.70$} & \textbf{$79.5$ / $23.6 \pm 2.4$} & $9{,}359$ & $0.1$ / $7.2$ / $4.2$ & $78.7$ \\
    Strict Non-Skip, $D{=}8$ ($43.5\text{K}$) & F2-RDA ($\epsilon^2{=}0$) & $81.58 \pm 0.80$ & $72.8$ / $7.1 \pm 0.7$ & $56{,}312$ & $34.3$ / $27.2$ / $82.9$ & $35.6$ \\
     & \textbf{Exact Eq.~\eqref{eq:causal}} & \textbf{$90.92 \pm 0.22$} & \textbf{$82.0$ / $26.7 \pm 1.5$} & $55{,}431$ & $34.2$ / $20.7$ / $67.7$ & $37.6$ \\
    Strict Non-Skip, $D{=}16$ ($87.0\text{K}$) & F2-RDA ($\epsilon^2{=}0$) & $71.58 \pm 0.52$ & $64.0$ / $2.5 \pm 0.4$ & $127{,}786$ & $50.5$ / $22.5$ / $79.5$ & $58.4$ \\
     & \textbf{Exact Eq.~\eqref{eq:causal}} & \textbf{$85.79 \pm 1.30$} & \textbf{$77.4$ / $14.9 \pm 2.3$} & $125{,}854$ & $49.4$ / $18.7$ / $64.9$ & $69.5$ \\
    \midrule
    \multicolumn{7}{@{}l}{\emph{B. Strict Non-Skip Layered Classification on MNIST ($784$-Bit Input, $12\text{ ep}, 5$ seeds)}} \\
    MNIST $4\text{K}{\times}6, B_w{=}4$ ($24\text{K}$) & F2-RDA ($\epsilon^2{=}0$) & $96.40 \pm 0.17$ & n/a & $28{,}427$ & $25.4$ / $23.4$ / $67.4$ & $42.0$ \\
     & \textbf{Exact Eq.~\eqref{eq:causal}} & \textbf{$96.87 \pm 0.16$} & n/a & $28{,}049$ & $26.2$ / $22.7$ / $63.1$ & $48.3$ \\
    MNIST $4\text{K}{\times}12, B_w{=}4$ ($48\text{K}$) & F2-RDA ($\epsilon^2{=}0$) & $95.24 \pm 0.22$ & n/a & $67{,}905$ & $46.7$ / $26.9$ / $84.8$ & $75.8$ \\
     & \textbf{Exact Eq.~\eqref{eq:causal}} & \textbf{$96.71 \pm 0.05$} & n/a & $66{,}951$ & $46.7$ / $24.4$ / $74.8$ & $88.3$ \\
    MNIST $4.8\text{K}{\times}6, B_w{=}6$ ($28.8\text{K}$) & F2-RDA ($\epsilon^2{=}0$) & $96.52 \pm 0.17$ & n/a & $28{,}975$ & $16.3$ / $19.9$ / $56.3$ & $52.0$ \\
     & \textbf{Exact Eq.~\eqref{eq:causal}} & \textbf{$96.85 \pm 0.08$} & n/a & $28{,}570$ & $16.9$ / $19.7$ / $52.3$ & $110.1$ \\
    MNIST $4.8\text{K}{\times}12, B_w{=}6$ ($57.6\text{K}$) & F2-RDA ($\epsilon^2{=}0$) & $95.87 \pm 0.13$ & n/a & $76{,}390$ & $39.3$ / $33.4$ / $84.8$ & $94.2$ \\
     & \textbf{Exact Eq.~\eqref{eq:causal}} & \textbf{$96.68 \pm 0.21$} & n/a & $75{,}060$ & $39.4$ / $30.6$ / $77.7$ & $220.6$ \\
    \bottomrule
  \end{tabular*}
\end{table}

\FloatBarrier
\section{Execution Modes and Memory Accounting}
\label{app:modes}

Tables~\ref{tab:modes} and~\ref{tab:10m_modes} report peak allocated, reserved, and steady GPU memory, host buffers, and process peak RSS in isolated runs on an RTX 4090.
We use binary units ($1\text{ MB}=2^{20}$ bytes, $1\text{ GB}=2^{30}$ bytes).
A packed spine circuit occupies $W(36+20(D-1))/8$ bytes, or $0.309\text{ MB}$ at $120\text{K}$ gates and $24.66\text{ MB}$ at $10.24\text{M}$ gates.
Storing both indices explicitly takes $0.515$ and $43.95\text{ MB}$, respectively.
Raw streaming bounds the input buffer by the micro-batch size, but the implementation retains per-example labels, votes, and packed stripe outputs.
For the integer runs in Table~\ref{tab:10m_modes}, we observed no floating-point tensor inputs or outputs in the PyTorch operations checked during an in-memory update or a streaming stripe.

Table~\ref{tab:modes} compares in-memory, raw-image, feature-plane, and reservoir training at $120\text{K}$ gates.
The in-memory runs first materialize the full thermometer encoding.
Table~\ref{tab:10m_modes} instead packs raw images in $3.00\text{ MB}$ chunks and uses a fixed consolidation split.

\begin{table}[!ht]
  \caption{Side-by-side comparison of execution modes on $120\text{K}$-gate CIFAR-10 ($W = 12{,}000, D = 10$, $3$ seeds in isolated processes on one RTX 4090).}
  \label{tab:modes}
  \vskip 0.08in
  \centering
  \scriptsize
  \setlength{\tabcolsep}{2.5pt}
  \renewcommand{\arraystretch}{1.14}
  \begin{tabular*}{\textwidth}{@{\extracolsep{\fill}}lcrrrrr@{}}
    \toprule
    \textbf{Execution Mode} & \textbf{0-Flt} & \textbf{Test Acc.\ ($\%$)} & \textbf{Time (s)} & \textbf{GPU Alloc/Res (MB)} & \textbf{Host (MB)} & \textbf{Peak RSS (MB)} \\
    \midrule
    \multicolumn{7}{@{}l}{\emph{In-Memory Full-Dataset Modes}} \\
    Tensor-Core \texttt{uint8} GEMM (\texttt{float-FD}) & No & $54.51 \pm 0.22$ & $90.6 \pm 0.9$ & $5{,}337.1$ / $6{,}776$ & $2{,}197.3$ & $4{,}335.7$ \\
    Bit-packed \texttt{uint64} kernel (\texttt{float-FD}) & No & $54.46 \pm 0.21$ & $23.0 \pm 0.1$ & $3{,}359.1$ / $4{,}782$ & $2{,}197.3$ & $4{,}334.3$ \\
    \texttt{float-free} in-memory (margin masks) & \textbf{Yes} & $51.63 \pm 0.53$ & $29.2 \pm 1.0$ & $3{,}359.1$ / $4{,}786$ & $2{,}197.3$ & $3{,}948.1$ \\
    \midrule
    \multicolumn{7}{@{}l}{\emph{Row-Major Raw-Image Streaming ($B_{\text{micro}} = 512$, external \texttt{uint8} images; $4.46\text{ MB}$ GPU at $B{=}128$)}} \\
    \textbf{Raw-image stream, \texttt{float-FD} ($S{=}10$)} & No & \textbf{$53.86 \pm 0.23$} & \textbf{$491.5 \pm 19.7$} & \textbf{$13.92$ / $26$} & \textbf{$1.55$} & \textbf{$1{,}093.2$} \\
    \textbf{Raw-image stream, \texttt{float-free} ($S{=}10$)} & \textbf{Yes} & \textbf{$50.35 \pm 0.35$} & \textbf{$537.9 \pm 50.4$} & \textbf{$20.16$ / $28$} & \textbf{$1.55$} & \textbf{$1{,}309.1$} \\
    \midrule
    \multicolumn{7}{@{}l}{\emph{Feature-Major Candidate-Plane Streaming ($\le 20\text{ MB}$ Device Memory, $275.7\text{ MB}$ Host Bit-Planes)}} \\
    Exact plane stream, \texttt{float-FD} ($S{=}1$) & No & $54.03 \pm 0.21$ & $1{,}545 \pm 418$ & $20.07$ / $30$ & $275.7$ & $3{,}848.7$ \\
    Exact plane stream, \texttt{float-free} ($S{=}1$) & \textbf{Yes} & $50.53 \pm 0.14$ & $2{,}087 \pm 86$ & $17.70$ / $32$ & $275.7$ & $3{,}844.4$ \\
    \midrule
    \multicolumn{7}{@{}l}{\emph{Bounded-Reservoir Online Micro-Batch Streaming ($B_{\text{micro}} = 128$)}} \\
    Windowed stream ($R{=}8{,}192$, \texttt{float-FD}) & No & $48.29 \pm 0.25$ & $24.6 \pm 3.3$ & $196.0$ / $270$ & $146.9$ & $1{,}723.1$ \\
    Windowed stream ($R{=}1{,}024$, \texttt{float-FD}) & No & $41.93 \pm 0.33$ & $16.9 \pm 2.5$ & $106.4$ / $134$ & $146.9$ & $1{,}712.6$ \\
    Single-pass online stream ($R{=}512$, \texttt{float-FD}) & No & $40.29 \pm 0.43$ & $44.1 \pm 1.0$ & $170.8$ / $300$ & $146.5$ & $1{,}733.6$ \\
    \texttt{float-free} stream ($R{=}1{,}024$) & \textbf{Yes} & $37.82 \pm 0.27$ & $20.9 \pm 3.4$ & $106.0$ / $132$ & $146.9$ & $1{,}394.6$ \\
    \texttt{float-free} stream ($R{=}512$, $3.8\text{ MB}$ steady) & \textbf{Yes} & $33.71 \pm 0.51$ & $21.3 \pm 4.1$ & $96.9$ / $116$ & $146.9$ & $1{,}393.1$ \\
    \bottomrule
  \end{tabular*}
\end{table}

\begin{table}[!ht]
  \caption{Supplementary device, steady-state, host-buffer, and process Peak RSS breakdown (in MB) for the locked-$t{=}0$, $12$-epoch, $3$-seed $10.24\text{M}$-gate CIFAR-10 runs in Table~\ref{tab:scaling}B ($W = 128{,}000, D = 80$), $120\text{K}$-gate raw-image streaming ($S_c = 20$), and $B_{\text{micro}} = 128$ memory probes.}
  \label{tab:10m_modes}
  \vskip 0.08in
  \centering
  \scriptsize
  \setlength{\tabcolsep}{1.6pt}
  \renewcommand{\arraystretch}{1.14}
  \begin{tabular*}{\textwidth}{@{\extracolsep{\fill}}@{}lcrrrrr@{}}
    \toprule
    \textbf{Locked-Split Mode / $B_{\text{micro}}{=}128$ Probe} & \textbf{0-Flt} & \textbf{Test Acc.\ ($\%$)} & \textbf{GPU Alloc / Res} & \textbf{Steady GPU} & \textbf{Host Buf} & \textbf{Peak RSS} \\
    \midrule
    $10.24\text{M}$ in-mem bit-packed, \texttt{float-FD} ($3$ sd, $12$ ep) & No & $57.99 \pm 0.10$ & $1{,}399.8$ / $1{,}590$ & $554.2$ & $3.00^\star$ & $1{,}460.0$ \\
    $10.24\text{M}$ in-mem bit-packed, \texttt{float-free} ($3$ sd, $12$ ep) & \textbf{Yes} & $54.66 \pm 0.30$ & $1{,}161.4$ / $1{,}280$ & $554.3$ & $3.00^\star$ & $1{,}386.2$ \\
    \textbf{$10.24\text{M}$ raw stream, \texttt{float-FD} ($B{=}512$, $3$ sd, $12$ ep)} & No & \textbf{$57.45 \pm 0.07$} & \textbf{$55.96$ / $72$} & \textbf{$43.53$} & \textbf{$1.55$} & $1{,}257.6$ \\
    \textbf{$10.24\text{M}$ raw stream, \texttt{float-free} ($B{=}512$, $3$ sd, $12$ ep)} & \textbf{Yes} & \textbf{$54.45 \pm 0.12$} & \textbf{$55.96$ / $72$} & \textbf{$43.53$} & \textbf{$1.55$} & $1{,}474.0$ \\
    $120\text{K}$ raw stream, \texttt{float-FD} ($S_c{=}20, B{=}512$, $3$ sd, $12$ ep) & No & $50.27 \pm 0.33$ & $19.34$ / $32$ & $12.67$ & $1.55$ & $1{,}104.7$ \\
    $120\text{K}$ raw stream, \texttt{float-free} ($S_c{=}20, B{=}512$, $3$ sd, $12$ ep) & \textbf{Yes} & $49.49 \pm 0.36$ & $22.19$ / $32$ & $12.66$ & $1.55$ & $1{,}308.4$ \\
    \midrule
    Probe: $120\text{K}$ raw ($S_c{=}20, B{=}128$, FD / \texttt{float-free}) & No / \textbf{Yes} & $16$-step probe & \textbf{$12.38$ / $16.42^\dagger$} & $7.32$ & \textbf{$0.42$} & $1{,}103\text{--}1{,}312$ \\
    Probe: $10.24\text{M}$ raw ($S_c{=}20, B{=}128$, FD / \texttt{float-free}) & No / \textbf{Yes} & $16$-step probe & \textbf{$43.05$ / $46.97^\dagger$} & $37.87$ & \textbf{$0.42$} & $1{,}256\text{--}1{,}425$ \\
    \bottomrule
  \end{tabular*}
  \vspace{3pt}
  {\raggedright\scriptsize $^\star$Packs the $146.5\text{ MB}$ raw CIFAR-10 training/consolidation binary once from disk through a $3.00\text{ MB}$ ($1{,}000$-image) host chunk buffer into GPU bit-planes without holding test images on device during training; streaming modes read sequential $B_{\text{micro}}$ raw \texttt{uint8} chunks directly without caching dataset bit-planes. $^\dagger$Peak GPU allocated memory for \texttt{float-FD} / \texttt{float-free} ($30\text{--}32\text{ MB}$ reserved at $120\text{K}$; $50\text{--}72\text{ MB}$ reserved at $10.24\text{M}$).\par}
\end{table}

\FloatBarrier
\section{Algorithm Pseudocode, Software Interface, and On-Chip 0-DSP FPGA Verification}
\label{app:hardware}

Algorithm~\ref{alg:bpac} describes the GPU training loop for Table~\ref{tab:scaling}.
After reserving $5{,}000$ training images for checkpoint selection, we fix the $80\% / 20\%$ proposal and consolidation split of the remaining pool at initialization and sample $K\in\{16,32\}$ candidate wires, including the current wire.
Each stripe contains $S_c$ spines per class ($2$ to $280$), with at most two sibling links per bundle for $B_w=2$.
The compact MNIST experiments use $K\in\{384,784\}$ for wire search.
For the integer margin in Eq.~\eqref{eq:hinge}, we select the strongest rival with cyclic tie-breaking,
\[
  r_b=\arg\max_{c\neq y_b}\bigl(2^{\lceil\log_2 C\rceil} C_c(x_b)+((b+c)\bmod C)\bigr).
\]
Table~\ref{tab:mode_plugins} gives the scoring and acceptance rules for both modes.
Spines allow $\mathcal{Q}_1=\{1,\dots,14\}$ and $\mathcal{Q}_{\ell\ge2}=\mathcal{Q}_1\setminus\{5,10\}$.
The default temperature is $\tau=\max(1.8,0.35\sqrt{G_c},0.02G_c)$, with $\tau=10$ on $8\text{K}$-width thermometer MNIST.
We sample at most $10\text{--}12$ active layers per step for $D>12$.
When $G_c \ge 200$ and $N \ge 1{,}024$, each proposal step applies an unbiased $80\%$ Bernoulli sample mask (scaled by $1.25$) within $\mathcal{I}_{\text{prop}}$; \texttt{float-FD} consolidation uses noise floors $\epsilon_{\text{prop}} = 3.5 \times 10^{-5} Z$ and $\epsilon_{\text{cons}} = 5 \times 10^{-6} Z$ with $Z = \frac{1}{|\mathcal{S}|}\sum_{g \in \mathcal{S}}\sum_{b \in \mathcal{B}} |w_{g,b}|$, combined on progressive depth stages ($D > 6$) with Studentized LCB thresholds $(z_{\text{prop}}, z_{\text{cons}})$ and variance floor $\sigma_0^2 = 16(Z / |\mathcal{I}_{\text{prop}}|)^2$.
Specifically, Table~\ref{tab:scaling}A expands depth in stages $(D_{\text{target}}, \text{epochs}, z_{\text{prop}}, z_{\text{cons}})$: $(6, 15, 0, 0) \to (16, 5, 0.45, 0.35) \to (100, 6, 0.85, 0.75)$ on MNIST; $(4, 15, 0, 0) \to (10, 8, 0.35, 0.25) \to (50, 7, 0.85, 0.75) \to (100, 6, 1.15, 1.05) \to (150, 6, 1.30, 1.20)$ on CIFAR-10 $W{=}12\text{K}$; $(4, 15, 0.15, 0.10) \to (12, 8, 0.65, 0.55) \to (20, 6, 0.95, 0.85) \to (80, 6, 1.25, 1.15)$ on CIFAR-10 $W{=}128\text{K}$; and $(4, 14, 0, 0) \to (16, 5, 0.65, 0.55) \to (80, 5, 1.10, 1.00)$ on CIFAR-100.
GPU runs also consider left-wire swaps in layer $1$ and optional two-gate edits.
The RTL uses $B_w=1$, initializes all gates to \textsc{Proj\_A}, and commits one spine per check.
Both cores use $4{,}096$ fixed holdout images.
The single-layer core uses margin $m=25$ and streams $12$ batches of $4{,}096$ images from a pool of $55{,}904$.
The four-layer core uses $m=7$.

\begin{algorithm}[!ht]
  \caption{\method Spine-Bundle Optimization ($B_w \ge 1$; Mode Plug-Ins in Table~\ref{tab:mode_plugins})}
  \label{alg:bpac}
  \footnotesize
  \algsetup{indent=1em}
  \begin{algorithmic}[1]
    \REQUIRE Binarized data $(X, Y)$ of size $N$, width $W = C G_c$, bundle width $B_w$, depth $D$, candidates $K$, stripe width $S_c$, epochs $E$.
    \STATE Split $\{1,\dots,N\}$ once at $t = 0$ into $80\%$ proposal split $\mathcal{I}_{\text{prop}}$ and locked $20\%$ consolidation split $\mathcal{I}_{\text{cons}}$.
    \STATE Initialize layer $1$ and set layers $\ell = 2,\dots,D$ to \textsc{Proj\_A} ($q = 12$); compute class vote sums $C_c(x_b) = \sum_{g \in \mathcal{G}_c} y_{D,g,b}$.
    \FOR{$\text{epoch} = 1$ \textbf{to} $E$}
      \STATE Partition $W / B_w$ bundles into class-balanced stripes $\{\mathcal{S}_t\}$ ($|\mathcal{S}_t| = C S_c$ lanes).
      \FOR{each stripe $\mathcal{S}$ and proposal subset $\mathcal{B} \subseteq \mathcal{I}_{\text{prop}}$}
        \STATE \textbf{1. Flip Propagation:} evaluate $2^{B_w}$-entry LOO loss table $R_b(\nu)$ from $C(x_b)$ (Table~\ref{tab:mode_plugins}, row~1).
        \STATE Sweep $s_{\ell,b}^{(r)}(\mu)=s_{\ell+1,b}^{(r)}(\Delta y_\ell(\mu))$ backward over nonzero patterns via Eq.~\eqref{eq:causal} (Appendix~\ref{app:causal}).
        \STATE \textbf{2. Bucket Accumulation:} sample $K$ candidate right wires $\mathcal{U}_{\ell,g}$ (primary inputs plus $B_w{-}1$ layer-$(\ell{-}1)$ sibling lanes, capping active sibling links at $2$ per bundle when $B_w = 2$).
        \STATE Accumulate $S_{11}(u)$ and marginals on $\mathcal{B}$ (Table~\ref{tab:mode_plugins}, row~2); recover $(S_{00}, S_{01}, S_{10}, S_{11})$.
        \STATE Score $(u, q) \in \mathcal{U}_{\ell,g} \times \mathcal{Q}_\ell$ via Eq.~\eqref{eq:score} minus gate-cost penalty; pick best $(\ell_g^\star, u_g^\star, q_g^\star)$ per lane (resolving intra-bundle conflicts sequentially).
        \STATE Evaluate candidate bundle top outputs $y_{D,g,b}^{\text{try}}$ and induced class-vote deltas $\Delta y_{g,b} = y_{D,g,b}^{\text{try}} - y_{D,g,b}$.
        \STATE \textbf{3. Gate Consolidation:} accept edits $\mathcal{A} \subseteq \mathcal{S}$ passing proposal and locked-split checks (Table~\ref{tab:mode_plugins}, row~3); revert $\mathcal{S} \setminus \mathcal{A}$.
        \STATE For each accepted bundle update, add the vote changes of all affected outputs to their class counts.
      \ENDFOR
    \ENDFOR
    \STATE \textbf{return} pruned discrete circuit $\mathcal{C} = (\mathcal{E}, \mathcal{T})$ (stripping unmodified \textsc{Proj\_A} wires).
  \end{algorithmic}
\end{algorithm}

\begin{table}[!ht]
  \caption{Mode-specific plug-ins for the three stages of Algorithm~\ref{alg:bpac} (\texttt{float-FD}: zero floating-point weights; strict \texttt{float-free}: zero floating-point operations).}
  \label{tab:mode_plugins}
  \vskip 0.06in
  \centering
  \scriptsize
  \setlength{\tabcolsep}{4pt}
  \renewcommand{\arraystretch}{1.22}
  \begin{tabular*}{\textwidth}{@{\extracolsep{\fill}}@{}>{\raggedright\arraybackslash}p{1.22in}>{\raggedright\arraybackslash}p{2.35in}>{\raggedright\arraybackslash}p{2.95in}@{}}
    \toprule
    \textbf{Stage / Plug-In} & \textbf{\texttt{float-FD} (Zero Floating-Point Weights)} & \textbf{Strict \texttt{float-free} (Zero Floating-Point Ops)} \\
    \midrule
    \textbf{1. Boundary feedback} &
      Exact LOO table $R_b(\nu)$ over $\nu \in \{0,\dots,2^{B_w}{-}1\}$ ($R_b(1)=(1-2y_{D,g,b})w_{g,b}$ at $B_w=1$). Sweep $2^{B_w}{-}1$ masks via Eq.~\eqref{eq:causal} and set $v_{\ell,g,b} = R_b(\nu_{\ell,g,b})(1 - 2 y_{\ell,g,b})$. &
      Margin $m = \max(2, \lfloor(\lfloor\sqrt{25 G_c}\rfloor{+}2)/4\rfloor)$; active bit $\eta_b = \mathbf{1}[C_{y_b} - C_{r_b} < m]$; bitmasks $M_{+,b}^{(c)} = \eta_b \wedge \mathbf{1}[c{=}y_b]$, $M_{-,b}^{(c)} = \eta_b \wedge \mathbf{1}[c{=}r_b]$, swapped by downstream inversion parity $\pi_{\ell,g,b}$ and masked by $s_{\ell,g,b}$. \\
    \textbf{2. Bucket $S_{11}$ \& penalty} &
      Scalar sum $S_{11}(u) = \sum_{b \in \mathcal{B}} v_{\ell,g,b}(a_{\ell,g,b} \wedge u_b)$; complexity penalty $\lambda\,\text{Cost}(q)$ scaled to $Z$. &
      Bitwise integer difference $S_{11}(u) = \operatorname{Popcount}(A \wedge U \wedge M_{+}) - \operatorname{Popcount}(A \wedge U \wedge M_{-})$; integer penalty $(\text{Cost}(q) - \text{Cost}(q_{\text{cur}})) + \mathbf{1}[q \neq q_{\text{cur}}]$. \\
    \textbf{3. Consolidation gate} &
      Let $g_b = R_b(\nu_{\text{try},b})$ ($\Delta y_{g,b} w_{g,b}$ at $B_w = 1$); accept iff $\sum_{b \in \mathcal{B}} g_b > \max\bigl(\epsilon_{\text{prop}},\, z_{\text{prop}}\sqrt{\sum_{\mathcal{B}} g_b^2 + \sigma_0^2}\bigr)$ and $\sum_{b \in \mathcal{I}_{\text{cons}}} g_b > \max\bigl(\epsilon_{\text{cons}},\, z_{\text{cons}}\sqrt{\sum_{\mathcal{I}_{\text{cons}}} g_b^2 + \sigma_0^2}\bigr)$. &
      Provisionally accept $\mathcal{A} = \{g : \Delta \mathcal{L}_{\text{hinge}}^{\text{prop}}(g) < 0 \text{ and } \Delta \mathcal{L}_{\text{hinge}}^{\text{cons}}(g) \le 0\}$ (Eq.~\ref{eq:hinge}); if the joint stripe violates either inequality, thin to top spine per class or revert ($\mathcal{A} \leftarrow \emptyset$). \\
    \bottomrule
  \end{tabular*}
\end{table}

\FloatBarrier
The \pkg library exposes discrete circuits through PyTorch-compatible modules (\texttt{LUTLayer}, \texttt{SpineBlock}, \texttt{GroupSum}, \texttt{AffineGroupSum}, and \texttt{BPACOptimizer}) while storing all circuit parameters as integer buffers ($\mathcal{E}, \mathcal{T}$) with \texttt{requires\_grad=False}.
In boundary \texttt{float-FD} mode, a readout-only \texttt{torch.autograd} bridge attaches solely to the $[B, C]$ class-sum tensor so arbitrary differentiable losses compute boundary loss reductions $r_{g,b}$ in $<0.02\text{ ms}$ without building an internal circuit graph (automatically recovering exact LOO targets via Equation~\eqref{eq:loo_ce} on cross-entropy and KL losses):

\noindent\begin{minipage}{\linewidth}
\begin{lstlisting}[style=icmlpy]
import torch.nn.functional as F
import bpac

model = bpac.Sequential(
    bpac.ThermometerEncoding(num_bits=15),
    bpac.SpineBlock(in_wires=46080, width=12000, depth=10),
    bpac.GroupSum(num_classes=10, tau="auto"),  # or bpac.AffineGroupSum(1) for regression
).to("cuda")

opt = bpac.BPACOptimizer(model, subspace_k=16, val_ratio=0.2)
for xb, yb in train_loader:                   # supports any PyTorch loss (CE, Huber, KL)
    opt.zero_grad()
    loss = F.cross_entropy(model(xb), yb, label_smoothing=0.05)
    loss.backward()                           # differentiates only [B, C] readout (~40 KB)
    opt.step()                                # consolidates discrete edits into (E, T)
\end{lstlisting}
\end{minipage}

In strict \texttt{float-free} mode, paired binary margin masks $(M_{+,b}, M_{-,b}) \in \{0, 1\}^2$ replace scalar readout differences and all bucket accumulations execute via $64$-bit (or $128$-bit in RTL) bitwise \texttt{AND}, \texttt{XOR}, and \texttt{Popcount} integers.
Trained circuits strip zero-cost \textsc{Proj\_A} pass-through wires in place and export directly to bit-exact C99 headers and synthesizable SystemVerilog netlists:

\noindent\begin{minipage}{\linewidth}
\begin{lstlisting}[style=icmlpy]
hw_opt = bpac.BPACOptimizer(model, mode="float_free")
hw_opt.fit((x_train, y_train), val_data=(x_val, y_val), epochs=8)

model.prune()                                 # strips zero-cost PROJ_A pass-through wires
model.to_verilog("deployed_circuit.v", pipelined=True)
model.to_c("deployed_circuit.h")              # bit-exact integer C99 inference header
\end{lstlisting}
\end{minipage}

\begin{figure}[!ht]
  \centering
  \includegraphics[width=0.88\textwidth]{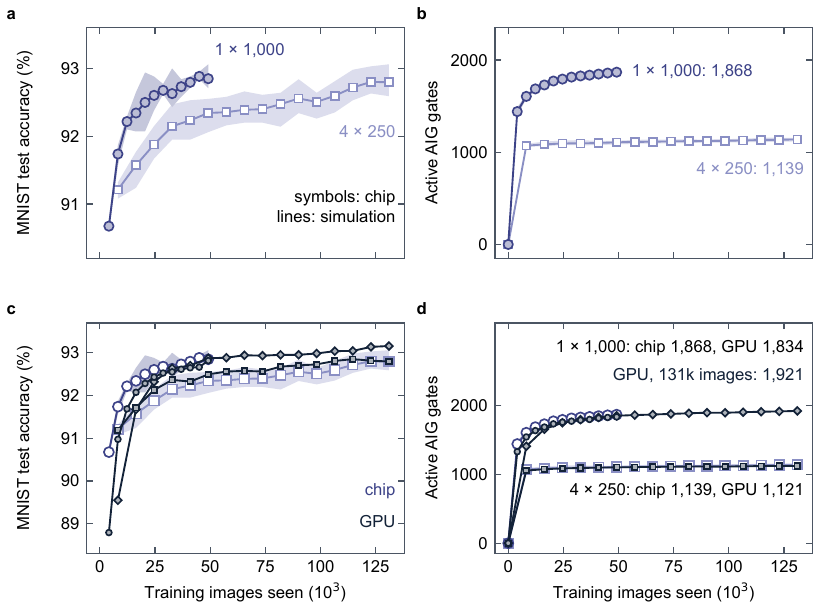}
  \caption{\textbf{Bit-exact RTL co-simulation and $5$-seed GPU protocol comparison for the on-chip FPGA trainer.}
    \textbf{(a, b)} On-board RFSoC 4x2 measurements at $150\text{ MHz}$ (symbols; $5$-seed mean and min-to-max band) overlaid on cycle-accurate \texttt{Verilator} RTL simulations (lines) for $1 \times 1{,}000$ and $4 \times 250$: every mini-batch accuracy, active AIG count, and final $36$-bit gate word matches bit-for-bit across all ten runs.
    \textbf{(c, d)} On-chip runs (indigo) vs.\ $5$-seed GPU software runs of the board protocol (dark; circles: $1 \times 1{,}000$ at $49\text{K}$ images; diamonds: $1 \times 1{,}000$ extended to $131\text{K}$ images; squares: $4 \times 250$ at $131\text{K}$ images).
    Accuracy matches across chip and GPU, and the $4$-layer spine cuts active AIGs by $39\%$ ($1{,}139$ chip / $1{,}121$ GPU vs.\ $1{,}868$ chip / $1{,}834$ GPU).}
  \label{fig:onchip_supp}
\end{figure}

\textbf{On-chip $0$-DSP FPGA implementation, bit-exact co-simulation, and power telemetry.}
In the Vivado 2023.1 synthesis for the RealDigital RFSoC 4x2 (AMD Zynq UltraScale+ \texttt{xczu48dr-ffvg1517-2-e}, running PYNQ Linux; Section~\ref{sec:silicon}), each gate occupies one $36$-bit \texttt{BRAM36} word (\texttt{[35:20]} left wire index, \texttt{[19:4]} right wire index, \texttt{[3:0]} LUT-2 truth table).
DDR4 stores a $6.49\text{ MB}$ ($1 \times 1{,}000$) or $15.00\text{ MB}$ ($4 \times 250$) packed binary stream.
A $4$-stage integer candidate-scoring pipeline closes post-route setup and hold timing at the $150.015\text{ MHz}$ Vivado constraint ($6.666\text{ ns}$ target period; $+0.011\text{ ns}$ hold slack, $0$ failing endpoints; $150.0\text{ MHz}$ measured board clock) with zero DSP blocks (Table~\ref{tab:fpga_postroute}).
Cycle-accurate \texttt{Verilator} 5.054 RTL co-simulation reproduces bit-identical final gate words and per-mini-batch accuracies across all ten board runs ($2$ topologies $\times 5$ seeds, with the board taking $431\text{--}677$ more clock cycles per run than ideal stall-free simulation, $<0.0001\%$ of total run cycles; Figure~\ref{fig:onchip_supp}a,b).
Comparing the board runs against $5$-seed GPU software runs of the same protocol shows matched accuracy and active AIG counts ($1{,}868$ chip vs.\ $1{,}834$ GPU on $1 \times 1{,}000$; $1{,}139$ chip vs.\ $1{,}121$ GPU on $4 \times 250$; Figure~\ref{fig:onchip_supp}c,d).
Individual gate words differ because the GPU updates $40$-spine random stripes whereas the RTL commits one spine ($S = 1$) per consolidation check in deterministic class-interleaved order.
Because the on-board \texttt{INA220} internal power register quantizes in coarse $200\text{ mW}$ steps, we integrate bus-voltage and current traces ($V \times I$ at $4\text{ mV}$ and $10\text{ mA}$ resolution, ${\sim}8.8\text{ mW}$ step) across $30$ consecutive full training runs ($213\text{--}258\text{ s}$ active window vs.\ $13\text{ s}$ idle baseline).
On $1 \times 1{,}000$, the shared $0.85\text{ V}$ core rail rises from $2.355\text{ W}$ to $2.584\text{ W}$ ($+228.8\text{ mW}$, $1.63\text{ J}$ dynamic energy over $7.10\text{ s}$) and total $9$-rail board power rises from $4.89\text{ W}$ to $5.12\text{ W}$ ($36.35\text{ J}$).
On $4 \times 250$, the core rail rises from $2.329\text{ W}$ to $2.614\text{ W}$ ($+284.6\text{ mW}$, $2.45\text{ J}$ over $8.60\text{ s}$) and total board power rises from $4.86\text{ W}$ to $5.14\text{ W}$ ($44.25\text{ J}$), compared with Vivado post-route trainer dynamic power estimates of $0.405\text{ W}$ and $0.427\text{ W}$ ($1.278\text{ W}$ device static, $2.38\text{ W}$ ARM PS8, $28.5\,^\circ\text{C}$ junction temperature).

\begin{table}[!ht]
  \caption{Vivado 2023.1 post-route utilization, timing closure at $150.015\text{ MHz}$ ($150.0\text{ MHz}$ board clock; hold WHS $= +0.011\text{ ns}$), $30$-run $0.85\text{ V}$ core-rail power delta, and $5$-seed on-board training summary on the RealDigital RFSoC 4x2 (\texttt{xczu48dr-ffvg1517-2-e}).}
  \label{tab:fpga_postroute}
  \vskip 0.08in
  \centering
  \scriptsize
  \setlength{\tabcolsep}{1.6pt}
  \renewcommand{\arraystretch}{1.15}
  \begin{tabular*}{\textwidth}{@{\extracolsep{\fill}}@{}lrrrrrrrr@{}}
    \toprule
    \textbf{On-Chip Topology} & \textbf{DSP48E2} & \textbf{Trainer LUTs$^\star$} & \textbf{FFs$^\star$} & \textbf{BRAM / URAM} & \textbf{WNS} & \textbf{$0.85\text{ V}$ $\Delta P$} & \textbf{Active AIG ($5$ sd)} & \textbf{MNIST Test ($5$ sd)} \\
    \midrule
    $1{\times}1{,}000$ ($49\text{K}$ imgs) & \textbf{$0 / 4{,}272$} & $14{,}506$ ($3.41\%$) & $5{,}240$ & $252$ / $28$ & $+0.925\text{ ns}$ & $+228.8\text{ mW}$ & $1{,}868$ ($1{,}836\text{--}1{,}887$) & \textbf{$92.85\%$ ($92.71\text{--}93.06$)} \\
    $4{\times}250$ ($131\text{K}$ imgs) & \textbf{$0 / 4{,}272$} & $17{,}789$ ($4.18\%$) & $4{,}795$ & $124.5$ / $40$ & $+0.735\text{ ns}$ & $+284.6\text{ mW}$ & \textbf{$1{,}139$ ($1{,}118\text{--}1{,}156$)} & \textbf{$92.80\%$ ($92.59\text{--}93.06$)} \\
    \bottomrule
  \end{tabular*}
  \vspace{3pt}
  {\raggedright\scriptsize $^\star$Trainer IP core utilization (out of $425{,}280$ CLB LUTs, $850{,}560$ FFs, $1{,}080$ \texttt{RAMB36}, $80$ \texttt{URAM}); including \texttt{AXI} SmartConnect and reset blocks, the full programmable-logic overlay uses $16{,}413$ LUTs ($3.86\%$) and $7{,}515$ FFs on $1{\times}1{,}000$, and $19{,}701$ LUTs ($4.63\%$) and $7{,}070$ FFs on $4{\times}250$, still with $0$ DSPs and $0 / 10{,}000$ software-readback test mismatches.\par}
\end{table}

\end{document}